\documentclass{article}
\PassOptionsToPackage{round,authoryear}{natbib}
\usepackage[preprint]{neurips_2026}
\usepackage[T1]{fontenc}

\usepackage{amsmath,amssymb,amsthm}
\usepackage{graphicx,booktabs,multirow}
\usepackage{xcolor,enumitem,setspace}
\definecolor{RevisionBlue}{HTML}{000000}
\DeclareRobustCommand{\rev}[1]{\textcolor{RevisionBlue}{#1}}
\usepackage{algorithm,algorithmic}
\usepackage{wrapfig}
\usepackage{caption}
\usepackage[hidelinks]{hyperref}
\usepackage{microtype}
\newtheorem{proposition}{Proposition}
\newtheorem{lemma}{Lemma}[section]
\theoremstyle{definition}
\newtheorem{assumption}[lemma]{Assumption}
\title{Aligning Denoising Generative Models\\with Reinforcement Learning\\for Structure-based Drug Design}
\author{Yizhen Luo$^{1,2,}$\thanks{Equal contribution}\ \,, Jiashuo Wang$^{1,2,*}$, \textbf{Suyuan Zhao$^{1,2}$, Zaiqing Nie$^{1,3,}$\thanks{Corresponding Author}}\\
  $^{1}$Institute of AI Industry Research (AIR), Tsinghua University\\
  $^{2}$Department of Computer Science and Technology, Tsinghua University\\
  $^{3}$Pharmolix Inc.\\
  \texttt{\{yz-luo22,wjs25,zhaosy23\}@mails.tsinghua.edu.cn}\\
  \texttt{zaiqing@air.tsinghua.edu.cn}     \\
} 
\date{}

\begin{document}
\maketitle
\suppressfloats[t] 

\begin{abstract}
Denoising generative models have been proven effective in structure-based drug design (SBDD), yet aligning them with molecular properties via gradient guidance or direct preference optimization often suffers from biased value estimation, inefficient data utilization, and off-policy issues. In this paper, we introduce RL4SBDD, a reinforcement learning framework that provides theoretical unification of existing alignment methods and formalization of their limitations. To address these limitations, we propose RL4SBDD-M, comprising (1) a reward-conditioned policy to avoid value estimations and fully leverage training data, (2) iterative self-distillation to mitigate the off-policy problem, and (3) a sampling strategy with mixed guidance and noise reduction to improve generation quality and efficiency. Optimizing for both binding affinity and synthesizability, RL4SBDD-M achieves a state-of-the-art success rate of 58.1\% on the CrossDocked2020 benchmark. With oracle-guided evaluation, this rises to 93.0\% within 50 generations, demonstrating promising potential for real-world therapeutic discovery. Code is available at \url{https://github.com/PharMolix/RL4SBDD}.
\end{abstract}

\section{Introduction}
\begin{figure}[tp]
\centering
    \includegraphics[width=0.95\linewidth]{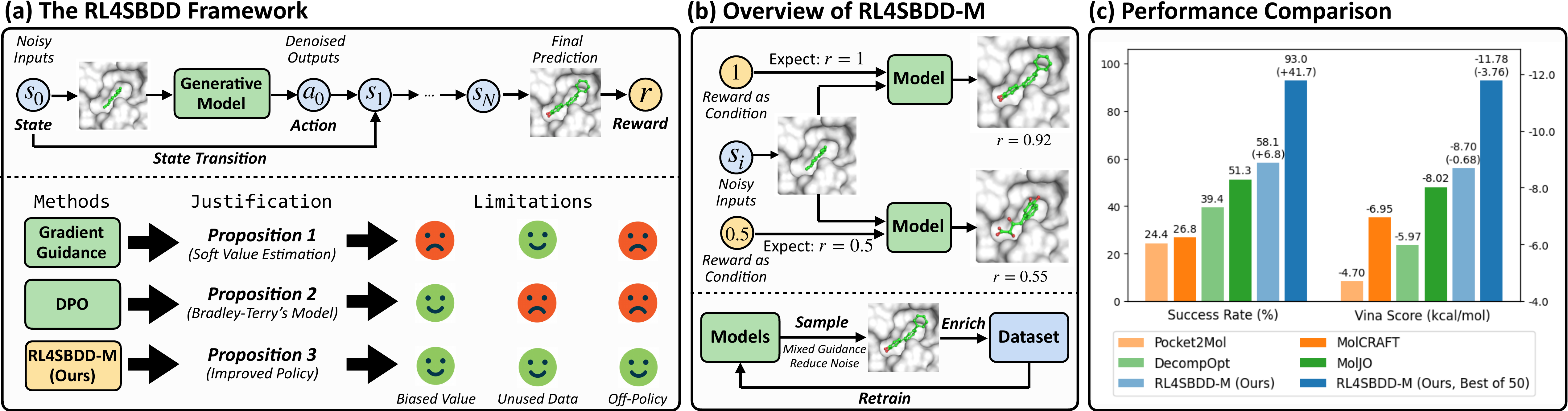}
\caption{Overview. (a) The RL4SBDD framework. We formulate denoising sampling as an MDP with verifiable rewards, unify existing alignment methods, and analyze their limitations. (b) RL4SBDD-M architecture. Our approach integrates a reward-conditioned policy, iterative self-distillation, and mixed guidance with reduced noise. (c) Performance comparison on CrossDocked2020. Our model achieves the best success rate of 58.1\% (single generation) and 93.0\% (50 generations).}
\label{fig:teaser}

\end{figure}
Structure-based drug design (SBDD) \citep{anderson2003process} is a pivotal task in pharmaceutical discovery, aiming to create molecules that selectively bind with a protein pocket. Recent advances in machine learning leverage denoising generative models, including diffusion models \citep{guan20233d, guan2023decompdiff}, flow matching \citep{zhang2024flexsbdd}, and Bayesian flow networks \citep{qu2024molcraft}, to solve SBDD as a generative task conditioned on 3D pocket structures. However, these models essentially mimic the distribution of training molecules, thereby inheriting their limitations such as moderate binding affinities, suboptimal synthesizability, and dissatisfactory ADME properties \citep{zhou2024decompopt,cheng2024decomposed}. This misalignment with the demands of drug design largely compromises the application of generative models in real-world SBDD practices.

Recently, several pioneering works have introduced preference alignment techniques to address this problem. One line \citep{qiu2025empower,zhou2026prior} trains regression models to predict alignment scores for noisy molecules and utilizes the gradients of these models to guide sampling. Another line \citet{gu2024aligning,lee2025enhancing} applies direct preference optimization (DPO) \citep{rafailov2023direct} by annotating winning and losing molecules and enhancing the likelihood to generate winners while suppressing losers.

Motivated by the success of reinforcement learning with verifiable rewards (RLVR) \citep{yu2025dapo, mroueh2025reinforcement}, we introduce \textbf{RL4SBDD}, a \textbf{R}einforcement \textbf{L}earning framework that unifies existing preference alignment methods for denoising generative models in \textbf{SBDD}. As illustrated in Fig. \ref{fig:teaser}(a), we interpret alignment goals as verifiable rewards and the sampling procedure of denoising generative models as a Markov decision process (MDP), and show that gradient guidance and DPO can be viewed as alternatives for optimizing the KL-constrained reward objective in soft RL \citep{haarnoja2017reinforcement}. This unified perspective not only clarifies their conceptual foundations but also reveals three key limitations. (1) \textbf{Biased Value}: Gradient guidance depends on soft value estimation \citep{schulman2017equivalence}, which is unreliable in the early stages of generation when the inputs are noisy. (2) \textbf{Unused Data}: \rev{Current DPO implementations in SBDD select only the best and worst among multiple molecules for a pocket as a preference sample to avoid likelihood displacement \citep{razinun2025intentional, chen2025compo}. Therefore, the majority of molecules remain unexploited, and the pairwise comparative structure of Bradley--Terry's model \citep{bradley1952rank} between these molecules is not guaranteed.} (3) \textbf{Off-Policy Distribution Shift}: Both gradient-based and DPO-based models are trained on the original dataset but sampled from a distribution reshaped by alignment objectives, leading to an off-policy distribution shift \citep{kumar2019stabilizing} that can degrade sampling quality. 

Building upon our framework, we propose RL4SBDD-M, a novel approach shown in Fig. \ref{fig:teaser}(b) to addresses these limitations. Specifically, we introduce a reward-conditioned policy model with theoretical grounding from the RL perspective. The model (1) \textbf{Bypasses Biased Value Estimations} by directly proposing advantageous actions, \textit{i.e.}, high-reward molecules during early sampling, and (2) \textbf{Leverages Supervision from All Training Data} by learning to generate molecules \textit{w.r.t.} the desired rewards. Moreover, we adopt an iterative training paradigm to (3) \textbf{Mitigate Off-Policy Distribution Shift} by continuously augmenting the training set with generated samples, which bridges training with the evolving sampling distribution. Finally, we design a sampling strategy that integrates mixed guidance and reduced noise, improving the quality and efficiency of molecule generation. 

As illustrated in Fig. \ref{fig:teaser}(c), using binding affinity and synthesizability as optimization objectives, RL4SBDD-M achieves a median Vina Score of -8.70 kcal/mol and a success rate of 58.1\% on the CrossDocked2020 dataset \citep{francoeur2020three}, outperforming MolJO \citep{qiu2025empower} by 6.8\% absolute gains in success rate with a $4.6\times$ speedup. Test-time scaling further boosts the success rate to 93.0\% within 50 generations. Experiments on more complicated rewards show that RL4SBDD-M effectively balances competing objectives, underscoring its potential in assisting real-world drug design.

Our contributions are summarized as follows:
\begin{itemize}[noitemsep,topsep=0pt,parsep=5pt,partopsep=0pt,leftmargin=15pt]
    \item We present RL4SBDD, a unified RL framework for aligning denoising generative models in SBDD.
    \item We propose RL4SBDD-M, a novel approach that addresses the limitations of prior works with reward conditioning, iterative self-distillation, and sampling with mixed guidance and reduced noise.
    \item We show that RL4SBDD-M achieves state-of-the-art performance on CrossDocked2020 with an average success rate of 58.1\% for a single generation and 93.0\% for the best of 50 generations.
\end{itemize}

\section{Related Work}
\textbf{Generative Models in Structure-based Drug Design.} Most existing studies formulate SBDD as a conditional generation problem that models the distribution of ligands given a protein pocket. Early works adopt sequence models to generate 1D SMILES strings \citep{bjerrum2017molecular} or 2D molecular graphs \citep{segler2018generating}. Subsequent research advances to 3D geometry modeling to better capture the atomic interactions within protein-ligand complexes. For example, \citet{ragoza2022generating} develops a variational autoencoder to model the atomic density grids of 3D molecules. \citet{luo20213d, peng2022pocket2mol} employ autoregressive models to sequentially choose and place atoms or molecular fragments within the pocket. More recent methods leverage denoising generative models such as diffusion models \citep{guan20233d, guan2023decompdiff}, flow matching \citep{zhang2024flexsbdd}, and Bayesian flow networks (BFN) \citep{qu2024molcraft} that progressively construct atom coordinates and types. In this work, we adopt BFN \citep{graves2023bayesian} as our backbone due to its efficiency and flexibility. 

\noindent \textbf{Reinforcement Learning for Preference Alignment.} Recently, reinforcement learning with verifiable rewards (RLVR) \citep{mroueh2025reinforcement, guo2025deepseek, wen2025reinforcement} has emerged as a popular paradigm for enhancing the instruction-following and reasoning capabilities of large language models (LLMs). Similar techniques have been successfully extended to other domains, including text-to-image generation \citep{wallace2024diffusion}, inverse folding \citep{ektefaie2025reinforcement}, and protein design \citep{wang2025proteinzero}. In SBDD, several works explore preference alignment using gradient guidance \citep{dorna2024tagmol,qiu2025empower}, direct preference optimization \citep{gu2024aligning,cheng2024decomposed,huang2025molform}, GFlowNet \citep{shen2024target, shen2025compositional}, or PPO \citep{zhang2026steering, xue2026fine}. To our knowledge, we are the first to unify alignment approaches for denoising generative models in SBDD and analyze their limitations systematically.

\begin{figure}[!tp]
\centering
    \includegraphics[width=0.95\linewidth]{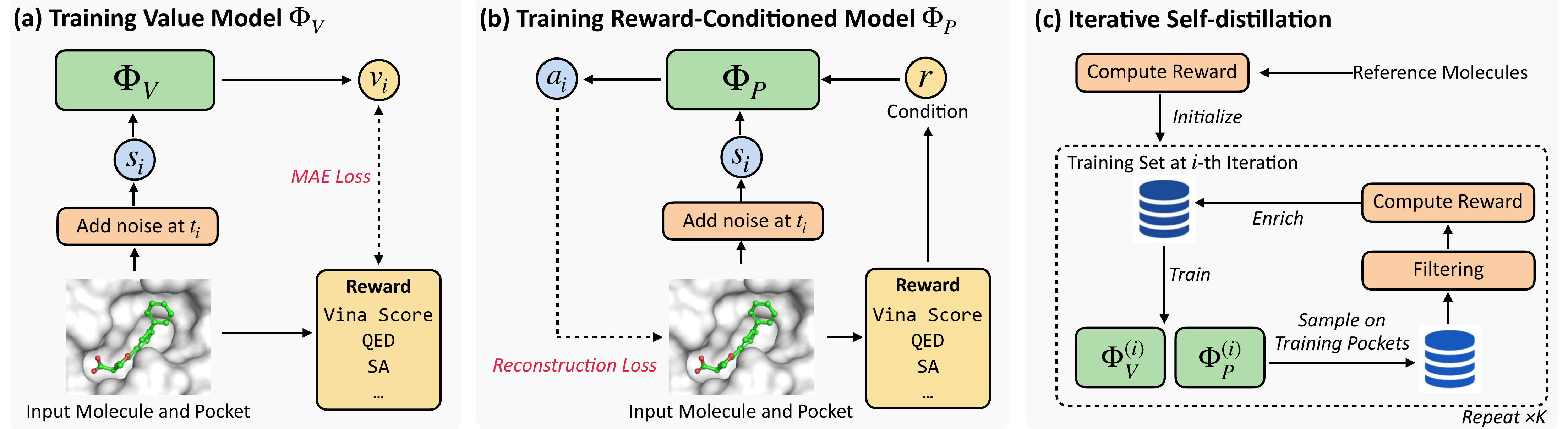}
\caption{The training process. (a) Value modeling. We perform soft value estimation by predicting the reward of a molecule based on its noisy intermediate. (b) Policy training. Rewards serve as condition inputs to reconstruct the molecule. (c) Iterative self-distillation. Generated samples are integrated into the dataset for subsequent training.} 
\label{fig:model_train}

\end{figure}
\section{The RL4SBDD Framework \label{sec:problem_form}}
\subsection{Problem Formulation}
Structure-Based Drug Design (SBDD) aims to produce a molecule $\mathbf{m}=\{(\mathbf{x}_M^{(i)}, \mathbf{v}_M^{(i)})\}_{i=1}^{N_M}$ in the molecular space $\mathcal{M}$ consisting of $N_{M}$ atoms conditioned on a protein pocket $\mathbf{p}=\{(\mathbf{x}_P^{(i)}, \mathbf{v}_P^{(i)})\}_{i=1}^{N_P}$ with $N_P$ atoms in the pocket space $\mathcal{P}$. Here, $\mathbf{x}_M^{(i)},\mathbf{x}_P^{(i)}\in \mathbb{R}^3$ represent the 3D coordinates of atoms within the molecule and pocket, and $\mathbf{v}_M^{(i)}\in \mathbb{R}^{K_M},\mathbf{v}_P^{(i)}\in \mathbb{R}^{K_P}$ denote their corresponding atomic features. In the remainder of the paper we omit the condition $\mathbf{p}$ for notational brevity.

\noindent \textbf{Preference Alignment as KL-Constrained Reward Maximization.} In real-world drug design, the ligand is expected to satisfy multiple objectives such as strong binding affinity with the pocket, high synthesizability, and favorable ADME properties \citep{hughes2011principles}. If such alignment goals can be quantified by an oracle function $r: \mathcal{M}\rightarrow \mathbb{R}$, the preference alignment problem could be formulated as optimizing the following KL-constrained reward maximization objective \citep{haarnoja2017reinforcement}:
\begin{equation}
\label{equ:objective}
    \pi^*=\mathop{\text{argmax}}_{\pi:\mathcal{P}\to \Delta(\mathcal{M})}\left(\mathop{\mathop{\mathbb{E}}_{\mathbf{m}\sim \pi}[r(\mathbf{m})]}-\alpha\cdot \mathcal{D}_{KL}(\pi||\pi_{\text{ref}})\right),
\end{equation}
where $\Delta(\mathcal{M})$ is the probability simplex over the molecular space $\mathcal{M}$, $\pi_\text{ref}$ is the output distribution of a reference model $\Phi_{\text{ref}}$ trained to approximate data distribution, and $\alpha$ is a hyperparameter. The closed-form solution of Eq. \ref{equ:objective} is: 
\begin{equation}
\label{equ:soft_optimal_policy}
    \pi^*(\mathbf{m})=\frac{\pi_{\text{ref}}(\mathbf{m})\exp\left(r(\mathbf{m})/\alpha\right)}{\mathop{\mathbb{E}}_{\mathbf{m}\sim \pi_{\text{ref}}}[\exp\left(r(\mathbf{m})/\alpha\right)]}.
\end{equation}
Notably, $\pi^*$ preserves SE(3)-invariance if $\pi_{\text{ref}}$ is guaranteed SE(3)-invariant by the design of generative models and the designed $r(\mathbf{m})$ is also invariant under 3D roto-translations.

\noindent \textbf{Markov Decision Process within Denoising Generative Models.} While most denoising generative models in SBDD define their sampling process via differential equations, we formulate the generation process based on actual practices that use discrete solvers. As illustrated in Fig. \ref{fig:teaser}(a), it starts from a noisy prior and refines the molecule with multiple denoising steps. By interpreting the noisy inputs at time $t_i$ as the state $\mathbf{s}_i\in \mathcal{S}$, the model output $\mathbf{a}_i=\Phi(\mathbf{s}_i;t_i)\in \mathcal{A}$ as the action, and the denoising step as the state transition kernel $p_T$, the generative process could be formed as a Markov decision process $\text{MDP}=(\mathcal{S},\mathcal{A},p_T,r,\gamma)$ \citep{sutton1998reinforcement}, where the reward $r$ is 0 for all intermediate states and is non-zero only upon the generation of the final molecule, and the decay factor $\gamma=1$. Specifically:
\begin{equation}
\label{equ:stepwise_policy}
\begin{aligned}
    &\pi (\mathbf{m}|\mathbf{s}_N)=p_O(\mathbf{m}|\mathbf{s}_N),\quad
    \pi(\mathbf{m}|\mathbf{s}_{i})=\mathop{\mathbb{E}}_{\mathbf{s}_{i+1}\sim p_T}\left[\pi(\mathbf{m}|\mathbf{s}_{i+1})\right],\quad \pi(\mathbf{m})=
    \mathop{\mathbb{E}}_{\mathbf{s}_0\sim p_I}[\pi(\mathbf{m}|\mathbf{s}_0)],\\
    &p_T(\mathbf{s}_{i+1}|\mathbf{s}_i,\mathbf{a}_i)=\text{Comb}(\mu_i\mathbf{s}_i,\rho_i \mathbf{a}_i,\sigma_i\mathbf{w}),\ \mathbf{w}\sim \mathcal{N}(0,\mathbf{I})
\end{aligned}
\end{equation}
where $N$ is the number of sampling steps, $p_O$ decodes the final state into a valid molecule, $p_I$ represents the prior distribution over initial states, $\text{Comb}(\cdot,\cdot,\cdot)$ is a combination operator, and $\mu_i,\rho_i,\sigma_i$ are hyperparameters derived from the noise schedule of the generative model.

\subsection{Unification and Analysis for SBDD Preference Alignment Strategies \label{sec:theory}}

\textbf{Analysis for Gradient Guidance.} Innovated by classifier guidance \citep{dhariwal2021diffusion} in image diffusion models, MolJO \citep{qiu2025empower} introduces a modified transition kernel $p_T^V(\mathbf{s}_{i+1}|\mathbf{s}_i,\mathbf{a}_i)\propto p_T(\mathbf{s}_{i+1}|\mathbf{s}_i,\mathbf{a}_i)\exp(-E(\mathbf{s}_{i+1})/\lambda)$, where $E$ is a latent energy function and $\lambda$ is a normalizing factor. The negative energy $-E$ is parameterized by a neural regression model $\Phi_V$ which learns to estimate the reward $r(\mathbf{m})$ from noisy states $\mathbf{s}_{i}$, as shown in Fig. \ref{fig:model_train}(a). The gradient of $\Phi_V$ is then used to guide the transition via a first-order approximation of the energy term as follows:
\begin{equation}
\label{equ:gg}
p^V_T(\mathbf{s}_{i+1}|\mathbf{s}_i,\mathbf{a}_i)\overset{\text{apx}}{\propto}p_T(\mathbf{s}_{i+1}|\mathbf{s}_i,\mathbf{a}_i)\exp(-E(\mathbf{s}_i)/\lambda) \cdot \exp(\Delta\mathbf{s}_i\nabla_{\mathbf{s}_i}\Phi_V(\mathbf{s}_i;t_i)/\lambda),
\end{equation}
where $\Delta\mathbf{s}_i$ is a constant indicating the difference between $\mathbf{s}_i$ and $\mathbf{s}_{i+1}$. In practice, the guidance is implemented via a specifically designed combination operation in Eq. \ref{equ:stepwise_policy} that yields $p_T^V$ exactly.

In light of value-based RL \citep{watkins1992q}, we interpret the energy model $\Phi_V$ as learning from a one-pass Monte Carlo estimation of the soft value function:
\begin{equation}
\label{equ:soft_value}
    \Phi_V(\mathbf{s}_i;t_i)\approx V_{\pi_{\text{ref}}}(\mathbf{s}_i) =\lambda \log\mathop{\mathbb{E}}_{\mathbf{m}\sim \pi_{\text{ref}}(\cdot|\mathbf{s}_i)}[\exp(r(\mathbf{m})/\lambda)].
\end{equation}
Based on Eq. \ref{equ:soft_value}, we can derive the following proposition, with detailed proofs in \rev{Appendix~\ref{app:proof_gg}}:
\begin{proposition}\label{prop:gg}
If $p_I$ is a Dirac distribution, then using the transition kernel $p_T^V$ in Eq. \ref{equ:gg} to perform sampling in Eq. \ref{equ:stepwise_policy} is equivalent to sampling from the optimal policy $\pi^*$ in Eq. \ref{equ:soft_optimal_policy}. Furthermore, the normalizing factor $\lambda$ coincides with the hyperparameter $\alpha$.
\end{proposition}

\noindent \textit{Remark.} For Bayesian Flow Networks adopted by MolCRAFT \citep{qiu2025empower} and our model, the initial state $\mathbf{s}_0$ is fixed and $p_I$ is indeed Dirac. For diffusion models that rely on Gaussian priors, we show that $\pi^*$ can be achieved with slight methodological modifications introduced in \rev{Appendix~\ref{app:proof_gg}}.

\begin{figure}[!tp]
\centering
\includegraphics[width=\linewidth]{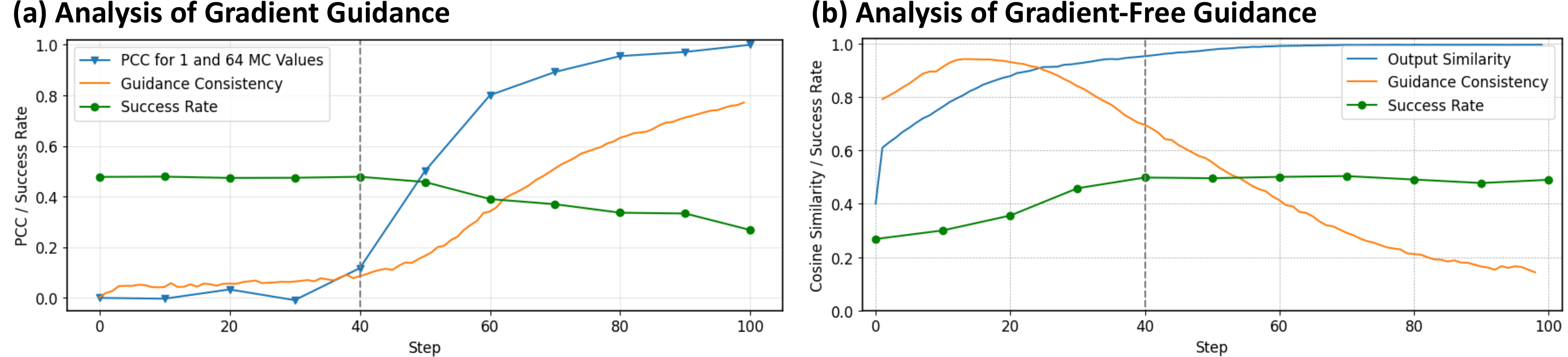}
\caption{\rev{Guidance analysis. (a) Gradient guidance. (b) Gradient-free guidance. Experimental details are given in Appendix~\ref{app:mix_guide}.}}
\label{fig:guidance_analysis}

\end{figure}

Despite theoretical guarantees, gradient guidance relies on one-pass Monte Carlo (MC) estimation of the soft value function. However, due to the noise sensitivity of molecules \citep{song2024unified}, slight perturbations in early generation steps may lead to drastically different and potentially invalid molecules, making value estimation extremely intractable. We provide empirical evidence in Fig. \ref{fig:guidance_analysis}(a), where the correlations between 1-pass and 64-pass MC estimation of $V_{\pi_{\text{ref}}}$ are near zero during the first 40\% sampling steps, leading to inconsistent guidance. Consequently, removing gradient guidance in these steps has a negligible impact on the quality of the generated molecules.

\noindent \textbf{Analysis for Direct Preference Optimization.} DPO \citep{rafailov2023direct} is a fine-tuning approach based on the Bradley–Terry (BT) probabilistic model \citep{bradley1952rank} that performs preference alignment with a pairwise preference dataset $\mathcal{D}$ by maximizing the likelihood of the model $\pi_{\Phi}$ to generate winning samples while minimizing it for losing samples. Existing denoising generative models in SBDD \citep{gu2024aligning,cheng2024decomposed,huang2025molform} perform DPO by approximating the probability of the overall sampling trajectory with forward probability $q(\mathbf{s}_i|\mathbf{m})$, detailed as follows:
\begin{equation}
\label{equ:dpo}
    \thinmuskip=2mu \medmuskip=2.5mu \thickmuskip=3mu\relax
    \mathcal{L}=-\mathop{\mathop{\mathbb{E}}_{(\mathbf{m}^+,\mathbf{m}^-)\sim \mathcal{D},i\sim U(1,N),}}_{\mathbf{s}_i^+\sim q(\cdot|\mathbf{m}^+),\mathbf{s}_i^-\sim q(\cdot|\mathbf{m}^-)}\log \sigma(\beta \Delta_p),\; \Delta_p=\log\frac{p_T(\mathbf{s}_{i+1}^+|\mathbf{s}_i^+,\mathbf{a}_i^+)}{p_T(\mathbf{s}_{i+1}^+|\mathbf{s}_i^+,\hat{\mathbf{a}}_i^+)}-\log\frac{p_T(\mathbf{s}_{i+1}^-|\mathbf{s}_i^-,\mathbf{a}_i^-)}{p_T(\mathbf{s}_{i+1}^-|\mathbf{s}_i^-,\hat{\mathbf{a}}_i^-)},
\end{equation}
where $\mathbf{a}_i=\Phi(\mathbf{s}_i;t_i),\hat{\mathbf{a}}_i=\Phi_{\text{ref}}(\mathbf{s}_i;t_i)$ are obtained by the current and reference policy models, $U(\cdot,\cdot)$ is the uniform distribution, and $\sigma$ denotes sigmoid. We refer readers to \citet{gu2024aligning} for detailed proofs for the following proposition: 

\begin{proposition}
    Eq. \ref{equ:dpo} is a upper bound of $\mathcal{D}_{KL}(\pi_{\Phi}\|\pi^*)$, where $\pi^*$ is the optimal policy in Eq. \ref{equ:soft_optimal_policy}.

\end{proposition}

Due to the narrow space of valid molecules \citep{lee2023exploring}, penalizing molecules with intermediate reward scores may lead to likelihood displacement \citep{razinun2025intentional, chen2025compo}, \textit{i.e.}, redistributing probability mass toward invalid structures. To address this issue, existing DPO implementations in SBDD construct preference pairs by selecting only the best and worst molecules among the $N_K$ candidates per protein target. \rev{However, such a choice does not guarantee that the BT structure, \textit{i.e.}, $\Pr(\mathbf{m}_1 \succ \mathbf{m}_2)=\sigma(r(\mathbf{m}_1)-r(\mathbf{m}_2))$, holds across all candidate molecules given the pocket.}

\noindent \textbf{Analysis for Off-Policy Distribution Shift.} To reduce the training cost, both gradient guidance and DPO train their models by applying forward probability $q(\mathbf{s}_i|\mathbf{m})$ to obtain noisy versions of molecules from an offline reference dataset, rather than by generating $\mathbf{s}_i$ along the sampling trajectory from $\mathbf{s}_0$. However, during actual sampling, the state distribution shifts toward high-reward regions, raising concerns about off-policy distributional shift \citep{kumar2019stabilizing}, \textit{i.e.}, the models may produce erroneous outputs on states outside the support of the training data.

\begin{figure}[!tp]
\centering
    \includegraphics[width=\linewidth]{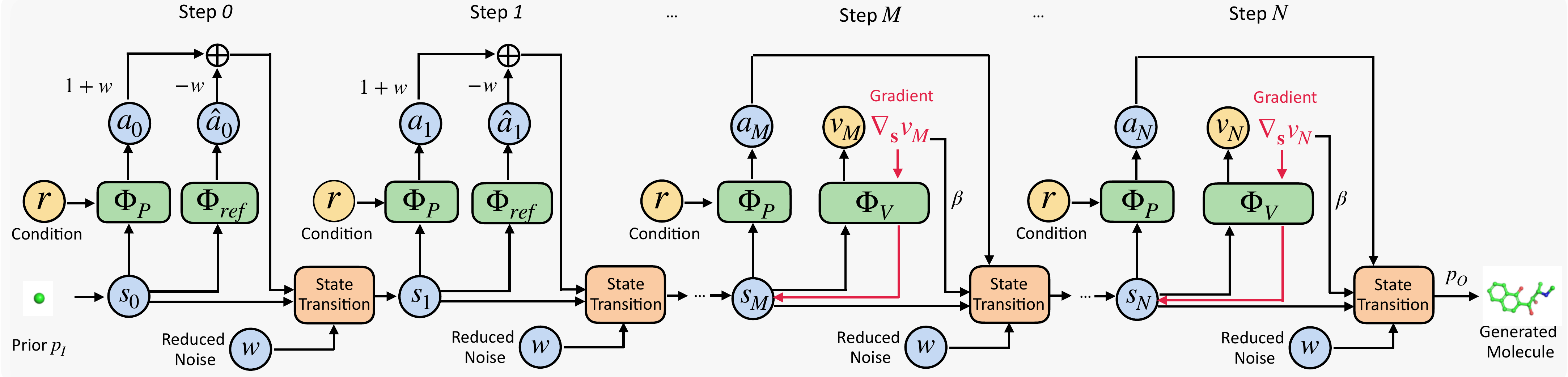}
\caption{The sampling procedure of RL4SBDD-M. We apply gradient-free guidance for the first $M=\lfloor\tau N\rfloor$ steps and gradient guidance for the remaining steps and introduce a noise reduction strategy.}
\label{fig:model_sample}

\end{figure}

\section{Method}
In this section, we present RL4SBDD-M, a novel approach within our framework that addresses the limitations of prior methods. First, we introduce a reward-conditioned policy model to bypass value estimation and enhance data utilization. Next, we present an iterative self-distillation process to mitigate off-policy distribution shift. Finally, we detail our sampling strategy with mixed guidance and noise reduction to improve sampling quality and efficiency. Full architectural details are available in \rev{Appendix~\ref{app:tech_details}}.

\subsection{A Policy Model Conditioned on Rewards \label{sec:policy_bfn}}

In light of the conditioning strategy in flow matching \citep{lipman2022flow}, we envision that directly proposing an advantageous action $\mathbf{a}_i$ is more tractable than finding an accurate estimation of soft values in early sampling stages. Furthermore, we expect the model to leverage supervision from all training samples, rather than focusing solely on likelihood maximization for high-reward molecules. 

To this end, we introduce a conditional policy model $\Phi_P(\mathbf{s}_i|R;t_i)$ that incorporates rewards $R$ as auxiliary condition labels, as illustrated in Fig. \ref{fig:model_train}(b). During training, we enforce the model to reconstruct the molecule $\mathbf{m}$ from its noisy version $\mathbf{s}_i$ given its reward $R=r(\mathbf{m})$, thereby harvesting supervision signals from every training sample. Since $\Phi_P$ has learned to generate molecules whose reward scores are consistent with the desired $R$, we condition the model on a sufficiently large reward at inference time. Moreover, we perform extrapolation via gradient-free guidance that combines the outputs of the conditional model $\Phi_P$ and the unconditional reference model $\Phi_{\text{ref}}$ to obtain a more advantageous action in the following:
\begin{equation}
\label{equ:gfg}
    \tilde{\mathbf{a}}_i=\Phi_P(\mathbf{s}_i|R;t_i)+w \Delta \Phi,\quad \Delta \Phi=\Phi_P(\mathbf{s}_i|R;t_i) - \Phi_{\text{ref}}(\mathbf{s}_i;t_i),
\end{equation}
where $w\ge 0$ is a hyperparameter controlling the guidance strength.

We provide theoretical justifications for reward conditioning ($w=0$) and gradient-free guidance ($w>0$) via the following proposition, with detailed proofs in \rev{Appendix~\ref{app:proof_gfg}}: 

\begin{proposition}\label{prop:gfg}
Using $\tilde{\mathbf{a}}_i$ in Eq. \ref{equ:gfg} to perform sampling in Eq. \ref{equ:stepwise_policy} is an improved policy over $\pi_{\text{ref}}$, and the guidance weight $w$ balances reward maximization and adherence to the reference policy.
\end{proposition}

\subsection{Iterative Self-Distillation \label{sec:offline_rl}}
To mitigate off-policy distribution shift, we adopt an iterative self-distillation paradigm \citep{lanchantin2025bridging} illustrated in Fig. \ref{fig:model_train}(c). Specifically, we initialize the policy and value models by training on the original dataset. At the $i$-th iteration, we sample $K$ molecules for each pocket using the current models and the sampling procedure described in the next section. We filter out duplicates, incomplete molecules, and PB-invalid molecules \citep{buttenschoen2024posebusters}, and compute their rewards. These newly generated molecules are added to the training set, progressively expanding the training distribution with generations from the updated policies.

\subsection{Sampling with Mixed Guidance and Reduced Noise}

While gradient guidance and gradient-free guidance yield significant benefits, they bring additional computation cost, including an extra forward pass through $\Phi_{\text{ref}}$ and a backward pass through $\Phi_V$. As discussed earlier, gradient guidance is largely ineffective in early sampling steps. Besides, Fig. \ref{fig:guidance_analysis}(b) shows that in the final 60\% generation steps, $\Phi_P$ and $\Phi_{\text{ref}}$ produce similar predictions, leading to inconsistent guidance. As a result, removing gradient-free guidance in these steps has little impact on sampling quality. These observations motivate a mixed guidance strategy that improves sampling efficiency without sacrificing performance. Specifically, we apply gradient-free guidance for the first $M=\lfloor\tau N\rfloor$ steps and gradient guidance in Eq. \ref{equ:gg} for the last $N-M$ steps, where $\tau\in [0,1]$ is a hyperparameter.

Moreover, by interpreting the state transition kernel $p_T(\mathbf{s}_{i+1}|\mathbf{s}_i,\mathbf{a}_i)$ in Eq. \ref{equ:stepwise_policy} as a predictor-corrector step \citep{song2019generative}, we note that the benefit of an improved action $\mathbf{a}_i$ in the predictor step could be diminished by the injected noise $\sigma_i\mathbf{w}$ in the corrector step. To this end, we introduce a reduction factor $\epsilon\in(0,1]$, modifying the noise to $\epsilon\sigma_i\mathbf{w}$. This adjustment allows users to trade off between diversity and quality, either placing greater emphasis on exploitation with $\mathbf{a}_i$ or encouraging exploration with the stochastic term $\sigma_i\mathbf{w}$. The overall sampling procedure is illustrated in Fig. \ref{fig:model_sample}.

\section{Experiments}
\begin{table}[!tp]
\centering
\caption{Performance comparison on the CrossDocked2020 test set {with an average molecular size of $\sim$ 22.8}. ($\uparrow$)/($\downarrow$) indicates the higher/lower the better. SR is short for success rate. Avg. and Med. are short for average and median. The best and second best results are marked bold and underlined.\label{tab:main_results}}
\setlength{\tabcolsep}{2.2pt} %
\resizebox{\linewidth}{!}{%
\begin{tabular}{lcccccccccccc}
\toprule
\multirow{2}{*}{Methods} 
& \multicolumn{2}{c}{Vina Score ($\downarrow$)} 
& \multicolumn{2}{c}{Vina Min ($\downarrow$)} 
& \multicolumn{2}{c}{Vina Dock ($\downarrow$)} 
& QED ($\uparrow$) 
& SA ($\uparrow$) 
& Clash ($\downarrow$)
& Div ($\uparrow$)
& SPM ($\downarrow$)
& SR ($\uparrow$) \\
 & Avg. & Med. & Avg. & Med. & Avg. & Med. & Avg. & Avg. & Avg. & Avg. & Avg. & Avg. \\
\midrule
Reference & -6.36 & -6.46 & -6.71 & -6.49 & -7.45 & -7.26 & 0.48 & 0.73 & 5.46 & - & - & 25.0\% \\
\midrule
Pocket2Mol \citeyearpar{peng2022pocket2mol} & -5.14 & -4.70 & -6.42 & -5.82 & -7.15 & -6.79 & 0.57 & 0.76 & 6.22 & 0.69 & 25.04 & 24.4\% \\ 
MolCRAFT \citeyearpar{qu2024molcraft} & -6.55 & -6.95 & -7.21 & -7.14 & -7.67 & -7.82 & 0.50 & 0.67 & 6.91 & 0.70 & \textbf{1.86} & 26.8\% \\
\midrule
AliDiff \citeyearpar{gu2024aligning} & -7.07 & -7.95 & -8.09 & -8.17 & -8.90 & -8.81 & 0.50 & 0.57 & 8.51 & \underline{0.73} & 54.31 & 10.6\% \\
MolJO \citeyearpar{qiu2025empower} & -7.52 & -8.02 & -8.33 & -8.34 & -9.05 & -9.13 & 0.56 & 0.78 & 6.72 & 0.66 & 16.10 & 51.3\% \\
{\citet{lee2025enhancing}} & -7.18 & -7.38 & -7.89 & -7.77 & -8.62 & -8.64 & 0.55 & 0.74 & 6.69 & - & - & - \\
DiffGui \citeyearpar{hu2025target} & -5.90 & -5.59 & -6.89 & -6.95  & -7.90 & -8.07 & 0.50 & 0.65 & 9.67 & 0.70 & 110.80 & 23.3\% \\
PAFlow \citeyearpar{zhou2026prior} & -8.31 & -8.92 & -8.79 & \underline{-8.96} & \underline{-9.46} & \underline{-9.49} & 0.49 & 0.57 & - & 0.71 & 7.17 & 16.2\% \\
SeFMol \citeyearpar{zhang2026steering} & -7.23 & -7.70 & -8.03 & -8.00 & -8.72 & -8.75 & \underline{0.63} & 0.60 & - & 0.69 & - & 18.4\% \\
DEPPA \citeyearpar{xue2026fine} & \underline{-8.50} & \rev{-8.63} & \underline{-8.91} & -8.90 & -9.38 & -9.33 & 0.57 & 0.69 & \textbf{5.59} & \textbf{0.78} & - & - \\
\midrule
RL4SBDD-M (Ours, $r_1$) & \textbf{-8.94} & \textbf{-9.34} & \textbf{-9.44} & \textbf{-9.47} & \textbf{-9.88} & \textbf{-9.95} & 0.51 & 0.70 & 6.43 & 0.55 & \underline{3.49} & 46.0\% \\ 
RL4SBDD-M (Ours, $r_2$) & -7.97 & \rev{\underline{-8.70}} & -8.67 & -8.87 & -9.20 & -9.28 & 0.54 & \textbf{0.85} & \underline{5.89} & 0.53 & \underline{3.49} & \textbf{58.1\%} \\ 
{RL4SBDD-M (Ours, $r_3$)} & -7.82 & -8.50 & -8.52 & -8.57 & {-8.89} & {-9.04} & \textbf{0.67} & {\underline{0.80}} & {6.04} & 0.54 & \underline{3.49} & {\underline{53.9\%}} \\ 
\bottomrule
\end{tabular}}

\end{table}

\subsection{Experiment Setup \label{sec:exp_setup}}
\textbf{Dataset.} We adopt the CrossDocked2020 dataset \citep{francoeur2020three} for training and evaluation. We follow previous works \citep{luo20213d,peng2022pocket2mol} and filter out poses with RMSD$>$1\,\AA{} and duplicate proteins with $>$30\% sequence identity, yielding 100K training poses and 100 test pockets. We randomly sample 100 molecules for each test pocket to ensure robust evaluation.

\noindent \textbf{Reward Design.} While RL4SBDD-M can be applied to arbitrary verifiable rewards, we perform experiments on three rewards to ensure fair comparison with prior approaches. Specifically, we adopt $r_1=$ Vina Score, $r_2=$ Vina Score + SA, and $r_3=$ Vina Score + SA + QED (see Metrics for definitions). We normalize each objective to $[0,1]$ and treat them as independent dimensions for the conditional inputs to $\Phi_P$ and the prediction objectives of $\Phi_V$. The gradients over multiple objectives of $\Phi_V$ are averaged during sampling.

\noindent \textbf{Implementation Details.} For $\Phi_V$ and $\Phi_P$, we adopt the same architecture as MolCRAFT \citep{qu2024molcraft} with $N=100$ sampling steps. The value model $\Phi_V$ is implemented as a 2-layer MLP with ReLU activation applied to ligand atom representations, with outputs averaged to predict values and trained using MAE loss. For the policy model $\Phi_P$, the reward conditions are concatenated as additional input features for each ligand atom, and the training objectives are the same as MolCRAFT \citep{qu2024molcraft}. We fix hyperparameters with guidance weight $1/\lambda=30,w=0.2$ and switch point $\tau=0.4$ during sampling. \rev{Starting from 100K training poses, we sample $K=8$ candidates per pocket per round. The cumulative training set contains approximately 826K samples after round 1 and 1.4M after round 2.} Additional implementation details and sensitivity analysis are in \rev{Appendices~\ref{app:tech_details} and~\ref{app:ablation}}.

\noindent \textbf{Baselines.} We compare our model with baselines ranging from pre-trained generative models \citep{peng2022pocket2mol,qu2024molcraft} and preference-aligned models \citep{gu2024aligning,qiu2025empower,hu2025target,lee2025enhancing,zhou2026prior,zhang2026steering,xue2026fine}. Details are available in \rev{Appendix~\ref{app:exp_setup}}.

\noindent \textbf{Metrics.} We evaluate our models along the following dimensions: (1) Pocket-binding affinity calculated by AutoDock Vina \citep{eberhardt2021autodock}, including \textbf{Vina Score}, \textit{i.e.}, raw energy of the generated pose, \textbf{Vina Min}, \textit{i.e.}, energy after local energy minimization, and \textbf{Vina Dock}, \textit{i.e.}, energy after global re-docking. (2) Molecular properties, including \textbf{QED} that measures drug likeliness, and \textbf{SA} that measures synthetic accessibility. (3) Conformational plausibility, measured by the number of \textbf{Steric Clashes}, \textit{i.e.}, ligand atoms within a threshold distance to protein atoms. Note that steric clashes do not necessarily indicate violations of physical constraints, as pocket structures may adjust upon binding \citep{harris2023benchmarking}. (4) Sampling diversity and efficiency, with \textbf{Div} measured by Tanimoto similarity \citep{bajusz2015tanimoto} over Morgan fingerprints of generated molecules, and \textbf{SPM} defined as the average seconds per generated molecule on a single NVIDIA A800 GPU. (5) \textbf{Success Rate}, the percentage of molecules with Vina Dock $<-8.18$, QED $>0.25$, SA $>0.59$, following \citet{long2022zero}.

\begin{figure}[!tp]
\centering
\includegraphics[width=\linewidth]{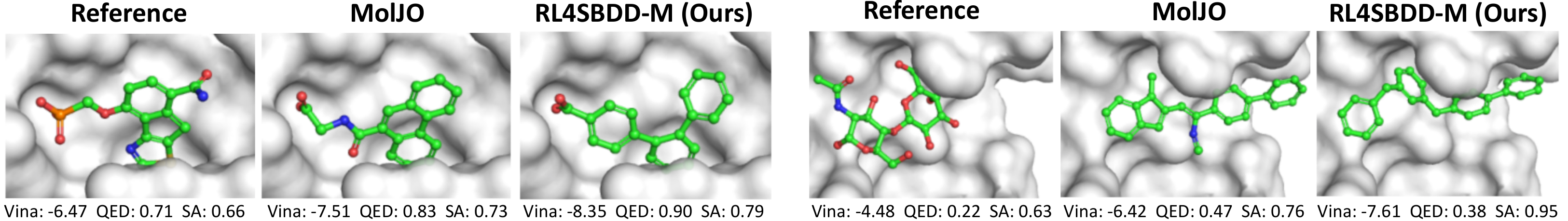}
\caption{\rev{Reference ligands and molecules generated by MolJO and RL4SBDD-M for 3KC1 (left) and 1UMD (right).}}
\label{fig:vis}

    \vspace{-3pt}
\end{figure}

\subsection{Main Results\label{sec:results}}
Since increasing ligand atom count significantly enhances binding affinity at the expense of synthesizability and drug-likeness \citep{pan2003consideration}, a fair evaluation requires controlling for size. Following MolCRAFT \citep{qu2024molcraft}, we sample prior atom counts aligned with reference ligands and evaluate baseline models under this distribution in Tab.~\ref{tab:main_results}. Baselines using larger atom counts are \rev{reported in Appendix~\ref{app:main_results}}, where our model still exhibits strong competitiveness under such out-of-distribution (OOD) settings. The key findings are as follows:

\noindent \textbf{RL4SBDD-M Outperforms the Best Model by 6.8\% in Success Rate with a 4.6$\times$ Speedup.} As shown in Tab. \ref{tab:main_results}, our model achieves the best median Vina Score of -9.34 and median Vina Dock of -9.95 by optimizing $r_1$ (Affinity). It also yields the best SA score of 0.85, and an average success rate of 58.1\% using $r_2$ (Affinity + SA), as well as the best QED score of 0.67 using $r_3$ (Affinity + SA + QED). We also provide visualizations in Fig. \ref{fig:vis}, where RL4SBDD-M generates better ligands compared to MolJO. In addition, RL4SBDD-M enjoys high sampling efficiency and is $\sim$4.6 times faster than MolJO, thanks to our mixed guidance strategy. %

\noindent \textbf{RL4SBDD-M Achieves a Balanced Trade-off between Multiple Objectives.} Consistent with prior findings \citep{qiu2025empower}, optimizing binding affinity alone with $r_1$ does not compromise drug-likeness and synthesizability. However, the incorporation of SA in $r_2$ leads to a slight degradation in Vina Score, and the introduction of QED in $r_3$ further compromises the other two objectives, highlighting the non-triviality of multi-objective optimization. Fortunately, RL4SBDD-M shows clear improvements over existing methods with a proper choice of the reward, demonstrating its robustness in handling multiple competing objectives.

\begin{figure}[!tp]
\centering
\includegraphics[width=\linewidth]{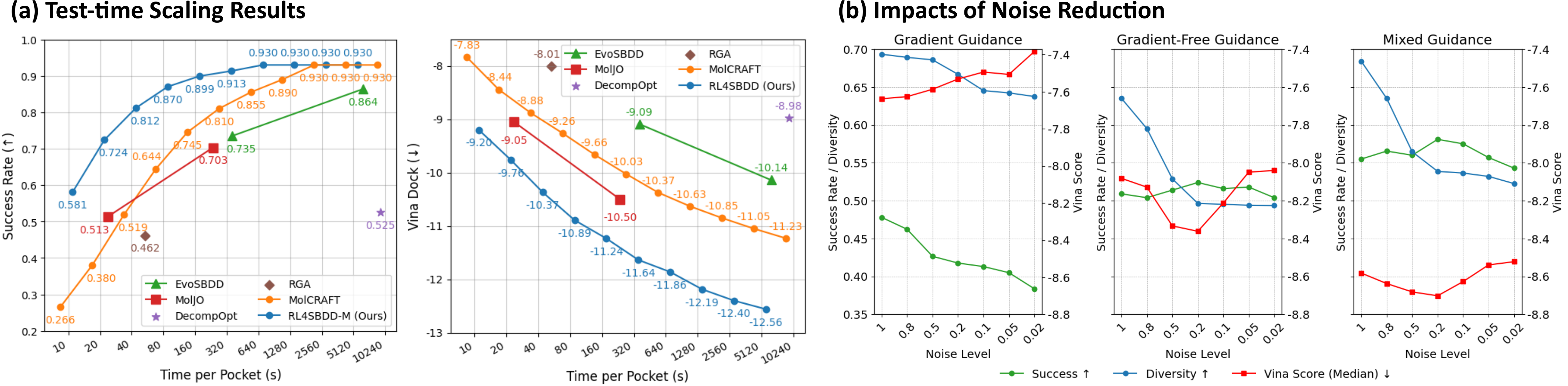}
\caption{\rev{(a) Test-time scaling. Success rate and Vina Dock score are shown against the time budget per pocket. (b) Noise reduction. Success rate, diversity and median Vina Score are shown at each noise level for gradient, gradient-free and mixed guidance.}}
\label{fig:is}
\end{figure}

\subsection{Test-time Scaling Analysis}
Motivated by the success of reasoning LLMs \citep{snell2024scaling}, we conduct a test-time scaling analysis to investigate if RL4SBDD-M could benefit from virtual screening. While prior methods perform search by iteratively modifying molecular components \citep{fu2022reinforced,cheng2024decomposed, reidenbach2024evosbdd}, we simply perform repeated sampling with the RL4SBDD-M model that optimizes $r_2$. Following \citet{zhou2024decompopt}, we select the best molecule among $N$ generations with oracle-based Z-score, and report success rate, Vina Dock, and the overall computational cost for both generation and oracle evaluation across models.

As shown in \rev{Fig.~\ref{fig:is}(a)}, both success rate and binding affinity steadily improve with increased inference computation, with RL4SBDD-M delivering the strongest performance. Notably, \textbf{RL4SBDD-M achieves a success rate of 93.0\% via 50 generations}, surpassing fine-tuned TacoGFN \citep{shen2024target} by 4.2\% while requiring just 8.8\% of its computational cost. %
Interestingly, MolCRAFT also attains a success rate of 93.0\% but requires 256 generations. Nevertheless, RL4SBDD-M yields substantially better Vina Dock scores across different computation budgets. These results indicate that our model does not simply concentrate the probability mass \citep{yue2025does} but effectively explores the chemical space to discover high-reward molecules.

\subsection{Ablation Studies}
\begin{wraptable}{r}{0.52\linewidth}
\vspace{-6pt}
\centering
\caption{\rev{Ablation study with $r_2$. Vina denotes the median Vina Score.} w/ full guide: applying both guidance in all steps. w/o $\Phi_P$: using $\Phi_{\text{ref}}$ as the policy model. w/o $\Phi_V$: removing gradient guidance. \label{tab:ablation}}
\footnotesize
\setlength{\tabcolsep}{2.5pt} %
\begin{tabular}{@{}clcccc@{}}
\toprule
\#Iters
& Model
& Vina ($\downarrow$)
& SA ($\uparrow$) 
& SPM ($\downarrow$)
& SR ($\uparrow$) \\
\midrule
\multirow{4}{*}{2} & RL4SBDD-M & \underline{-8.70} & \textbf{0.85} & 3.49 & \underline{58.1\%} \\
 & w/ full guide & \textbf{-8.80} & \underline{0.83} & 6.62 & \textbf{58.2\%} \\
 & w/o $\Phi_P$ & -8.18 & 0.76 & 2.60 & 47.4\%  \\
 & w/o $\Phi_V$ & -8.38 & \textbf{0.85} & \underline{1.34} & 54.2\% \\
 \midrule
 \multirow{3}{*}{1} & RL4SBDD-M & -8.55 & 0.81 & 3.49 & 55.7\% \\
 & w/o $\Phi_P$ & -8.16 & 0.76 & 2.60 & 47.8\% \\
 & w/o $\Phi_V$ & -7.98 & 0.81 & \underline{1.34} & 47.7\% \\
 \midrule
  \multirow{4}{*}{0} & RL4SBDD-M & -8.33 & 0.75 & 3.49 & 52.0\% \\
 & w/o $\Phi_P$ & -7.61 & 0.77 & 2.60 & 46.6\% \\
 & w/o $\Phi_V$ & -7.66 & 0.76 & \underline{1.34} & 41.5\% \\
  & w/o both & -6.84 & 0.68 & \textbf{0.93} & 24.9\% \\
\bottomrule
\end{tabular}
\end{wraptable}
To assess the contribution of each design component, we conduct a series of ablation studies using $r_2$ with key results summarized below (see \rev{Appendix~\ref{app:ablation}} for more analysis).

\noindent \textbf{Mixed Guidance Improves Sampling Efficiency without Sacrificing Performance.} As shown in Tab. \ref{tab:ablation}, removing either gradient-free guidance in early sampling or gradient guidance in later stages results in significant performance degradation. Conversely, applying both forms of guidance throughout all steps maintains performance but leads to a higher computational cost, confirming the advantage of our mixed guidance strategy. We further explore the choice of the switching point $\tau$ in \rev{Appendix~\ref{app:ablation}}, where the optimal value $\tau=0.4$ aligns with our earlier observations in Fig. \ref{fig:guidance_analysis}.

\noindent \textbf{Reducing Noise Trades Diversity for Quality.} We experiment with different noise scales $\epsilon$ in \rev{Fig.~\ref{fig:is}(b)}. Interestingly, the performance of gradient guidance declines as noise decreases, while $\Phi_P$ and mixed guidance achieve improved sampling performance at the expense of reduced diversity as $\epsilon$ decreases to 0.2. Moreover, RL4SBDD-M achieves a reasonable diversity of 0.53 using $\epsilon=0.2$ and 0.68 using $\epsilon=1$, the latter of which is comparable to the reference model MolCRAFT that achieves a diversity of 0.70. %

\noindent \textbf{Iterative Self-distillation Boosts Performance.} Tab. \ref{tab:ablation} reports the performance after each RL iteration. The conditional policy model $\Phi_P$ achieves substantial gains in binding affinity and SA after each iteration, while $\Phi_V$ shows limited improvements in the second iteration, potentially reflecting the greater difficulty of learning a generator compared to a verifier \citep{swamy2025all}.

\section{Conclusion and Discussion \label{sec:discussion}}
In this work, we introduce RL4SBDD, a systematic RL framework that unifies existing preference alignment strategies for denoising generative models in structure-based drug design and analyzes their limitations. Drawing insights from the RL community, we introduce RL4SBDD-M, a novel approach that integrates a reward-conditioned policy model, iterative self-distillation, and sampling with mixed guidance and reduced noise. Experiment results show that RL4SBDD-M generates high-reward molecules, achieving state-of-the-art performance on the CrossDocked2020 benchmark while maintaining high sampling efficiency. Moreover, when equipped with oracles, our model attains outstanding results via test-time scaling.

Collectively, these results demonstrate the effectiveness of our approach, and also reveal several opportunities for further exploration: (1) developing more advanced RL algorithms to strengthen optimization, (2) investigating a wider range of reward objectives and more realistic \textit{in silico} surrogates, and (3) extending our framework to other domains such as protein and material design.

\bibliographystyle{plainnat}
\bibliography{references}

\clearpage
\appendix
\section*{Appendix}
\setcounter{equation}{0}
\setcounter{figure}{0}
\setcounter{table}{0}
\renewcommand{\theequation}{A\arabic{equation}}
\renewcommand{\thefigure}{A\arabic{figure}}
\renewcommand{\thetable}{A\arabic{table}}
\renewcommand{\theHequation}{appendix.\arabic{equation}}
\renewcommand{\theHfigure}{appendix.\arabic{figure}}
\renewcommand{\theHtable}{appendix.\arabic{table}}
\section{Bayesian flow networks in structure-based drug design \label{app:bfn}}
\textbf{An overview of Bayesian flow networks (BFN).} BFN \citep{graves2023bayesian} formulates generative modeling as an iterative exchange of messages between a sender and a receiver. The sender distribution $p_S(\mathbf{y}_i|\mathbf{m};\alpha_i)$ generates a perturbed representation $\mathbf{y}_i$ by injecting noise to each dimension of the molecule $\mathbf{m}$ and sends it to the receiver. The amount of perturbation is defined by a noise schedule $\beta_i=\sum_{j=0}^i \alpha_j$ with respect to the accuracy $\alpha_i$. Instead of operating on the noisy sample space of $\mathbf{y}_i$, the receiver maintains Bayesian posterior parameters $\theta_i$ that capture the key features of molecules. Starting from a prior $\theta_0$, these parameters are progressively updated based on noisy observations $\mathbf{y}_i$ from the sender with a Bayesian update function $h(\theta_{i-1},\mathbf{y}_i;\alpha_i)$. This process yields the Bayesian update distribution as follows:
\begin{equation}
\begin{aligned}
    p_U(\theta_i|\theta_{i-1},\mathbf{m};\alpha_i)=\mathop{\mathbb{E}}_{\mathbf{y}_i\sim p_S}\left[\delta\left(\theta_i-h(\theta_{i-1},\mathbf{y}_i;\alpha_i)\right)\right],
\end{aligned}
\end{equation}
where $\delta(\cdot)$ is Dirac distribution. 

According to the additive property of accuracy \citep{graves2023bayesian}, the Bayesian flow distribution over the parameters $\theta_i$ could be derived in a closed form, thereby avoiding the need for computationally expensive simulation during training:
\begin{equation}
\label{equ:add_acc}
p_F(\theta_i|\mathbf{m};\beta_i)=\mathop{\mathbb{E}}_{\theta_1,\theta_2,\cdots,\theta_{i-1}\sim p_U} p_U(\theta_i|\theta_{i-1},\mathbf{m};\alpha_i)=p_U(\theta_i|\theta_0,\mathbf{m};\beta_i) .
\end{equation}
Given the Bayesian posterior $\theta_{i-1}$ at time $t_i$, the goal of BFN is to estimate the output distribution $p_O(\hat{\mathbf{m}}|\Phi(\theta_{i-1},t_i))$ of the clean molecule $\mathbf{m}$ via a neural network $\Phi$. The receiver distribution is then obtained by applying the sender's corruption process and marginalizing over $\hat{\mathbf{m}}$:
\begin{equation}
    p_R(\mathbf{y}_i|\theta_{i-1};t_i,\alpha_i)=\mathop{\mathbb{E}}_{\hat{\mathbf{m}}\sim p_O}\left[p_S(\mathbf{y}_i|\hat{\mathbf{m}};\alpha_i)\right].
\end{equation}
The training objective is the KL-divergence between the sender and receiver distributions:
\begin{equation}
    \mathcal{L}=\mathop{\mathbb{E}}_{\mathbf{m}\sim \mathcal{D},i\sim U(1,\hat{N}),\ \theta_{i-1}\sim p_F}\left[\mathcal{D}_{KL}(p_S(\mathbf{y}_i|\mathbf{m};\alpha_i)\|p_R(\mathbf{y}_i|\theta_{i-1};t_i,\alpha_i))\right],
\end{equation}
where $\mathcal{D}$ is the training dataset, $U(\cdot,\cdot)$ is uniform distribution, and $\hat{N}$ is the number of message exchange iterations.

\textbf{Joint modeling of continuous and discrete modalities in molecular design.} A molecule consists of continuous atom coordinates $\mathbf{x}$ and atom types $\mathbf{v}$ (we omit the subscript $\cdot_{\mathcal{M}}$ for brevity). A key advantage of applying BFN in molecular generation is that it models data distribution in the parameter space, enabling a unified handling of both continuous and discrete modalities. Specifically, the parameters can be decomposed as $\theta_i\overset{\text{def}}{=}[\theta_i^{\mathbf{x}},\theta_i^{\mathbf{v}}]$. The continuous atom coordinates $\mathbf{x}$ is modeled by $\mathbf{x}_i\sim \mathcal{N}(\mathbf{x}_i|\mu_i,\rho_i^{-1}\mathbf{I})$ with $\theta_i^{\mathbf{x}}=\{\mu_i,\rho_i\}$, where $\mu_i$ is predicted by the model and $\rho_i$ is determined by the accuracy schedule $\alpha_i$. The corresponding sender and receiver distributions for $\mathbf{x}_i$ and the Bayesian update function are then defined as follows:
\begin{equation}
    \begin{aligned}
    &p_S^{\mathbf{x}}(\mathbf{y}_i^{\mathbf{x}}|\mathbf{x};\alpha_i^{\mathbf{x}})=\mathcal{N}(\mathbf{y}_i^{\mathbf{x}}|\mathbf{x},(\alpha_i^{\mathbf{x}})^{-1}\mathbf{I})\\
    &p_R^{\mathbf{x}}(\mathbf{y}_i^{\mathbf{x}}|\theta_{i-1}^{\mathbf{x}};t_i)=\mathcal{N}(\mathbf{y}_i^{\mathbf{x}}|\Phi(\theta_{i-1};t_i)^{\mathbf{x}},(\alpha_i^{\mathbf{x}})^{-1}\mathbf{I})\\
    & h(\{\mu_{i-1},\rho_{i-1}\},\mathbf{y}_i^{\mathbf{x}};t_i)=\left\{\frac{\mu_{i-1}\rho_{i-1}+\mathbf{y}_i^{\mathbf{x}}\alpha_i^{\mathbf{x}}}{\rho_{i-1}+\alpha_i^{\mathbf{x}}},\rho_{i-1}+\alpha_i^{\mathbf{x}}\right\}
    \end{aligned}
\end{equation}
The training objective for continuous variables is as follows:
\begin{equation}
\label{equ:bfn_loss_c}
    \mathcal{L}_c=\mathop{\mathbb{E}}_{(\mathbf{x},\mathbf{v})\sim \mathcal{D},i\sim U(1,\hat{N}),\theta_{i-1}\sim p_F}\frac{\alpha_i}{2}\bigg\|\mathbf{x}-\Phi(\theta_{i-1};t_i)^{\mathbf{x}}\bigg\|^2
\end{equation}
For discrete atom features $\mathbf{v}$, the parameters are defined on the probability simplex $\theta_i^{\mathbf{v}}\in\mathbb{R}^{K-1}$. The corresponding sender and receiver distributions and the Bayesian update function are given in the following:
\begin{equation}
\begin{aligned}
&p_S^\mathbf{v}(\mathbf{y}_i^{\mathbf{v}}|\mathbf{v};\alpha_i^{\mathbf{v}})=\mathcal{N}(\mathbf{y}_i^{\mathbf{v}}|\alpha^{\mathbf{v}}_i(K\mathbf{v}-1),\alpha_i^{\mathbf{v}}K\mathbf{I}),\\
&p_R^{\mathbf{v}}(\mathbf{y}_i^{\mathbf{v}}|\theta_{i-1}^{\mathbf{v}};\alpha'_i)=\left[\sum_{k=1}^K (\Phi(\theta_{i-1};t_i)^{\mathbf{v}})_{k}^{(d)}\cdot p_S^{\mathbf{v}}(\mathbf{y}_i^\mathbf{v}|\mathbf{e}_k;\alpha_i^{\mathbf{v}})\right]_{d=1,2,\cdots,N}\\
&h(\theta_{i-1}^{\mathbf{v}},\mathbf{y}_i^{\mathbf{v}};t_i)=\frac{\exp(\mathbf{y}_i^{\mathbf{v}})\theta_{i-1}^{\mathbf{v}}}{\sum_{k=1}^K\exp(\mathbf{y}_i^{\mathbf{v}})(\theta_{i-1}^{\mathbf{v}})_k}\\
\end{aligned}
\end{equation}
Here $\mathbf{e}_k\in \mathbb{R}^{K}$ is the one-hot vector for the $k$-th dimension, $(\Phi(\theta_{i-1};t_i)^{\mathbf{v}})_k^{(d)}$ denotes the predicted probability for the $k$-th class of the $d$-th atom. The training objective is defined as follows:
\begin{equation}
\label{equ:bfn_loss_d}
\mathcal{L}_d=\mathop{\mathbb{E}}_{(\mathbf{x},\mathbf{v})\sim \mathcal{D},i\sim U(1,\hat{N}),\theta_{i-1}\sim p_F}\left[\mathcal{D}_{KL}(p_S^\mathbf{v}(\mathbf{y}_i^{\mathbf{v}}|\mathbf{v},\alpha'_i)||p_R^{\mathbf{v}}(\mathbf{y}_i^{\mathbf{v}}|\theta_{i-1}^{\mathbf{v}},\alpha'_i))\right]
\end{equation}
The KL divergence is calculated via Monte Carlo estimation. We refer readers to \citep{graves2023bayesian} for detailed justifications for its modeling of continuous and discrete variables.

\begin{table}[!tp]
\centering

\caption{Analogy between BFN and RL terms. \label{tab:bfn_rl}}
\begin{tabular}{l|l}
\toprule
BFN terms & RL terms \\
\midrule
Parameters $\theta_i$ & States $\mathbf{s}_i\in \mathcal{S}$ \\
Outputs of $\Phi(\theta_{i-1};t_i)$  & Actions $\mathbf{a}_i\in \mathcal{A}$\\
Bayesian updates $p_U^\mathbf{x}$ and $p_U^\mathbf{v}$ &  State-transition kernel $p_T(\mathbf{s}_i|\mathbf{s}_{i-1},\mathbf{a}_i)$ \\
Prior belief $\theta_0$ & Initial state $\mathbf{s}_0\sim p_I$ \\
Decoding $\theta_{N-1}$ into $\mathbf{m}$ & Output step $p_O$ \\
Bayesian flow distribution $p_F(\theta_i|\mathbf{m};\beta_i)$ & Forward distribution $q(\mathbf{s}_i|\mathbf{m})$ \\
\bottomrule
\end{tabular}
\end{table}

\textbf{Sampling with reduced noise, back correction, and gradient guidance.} In the original BFN, the prior beliefs for continuous and discrete components are initialized as $\theta_0^{\mathbf{x}}=\mathbf{0}$ and $\theta_0^{\mathbf{v}}=[1/K]_{N_{\mathcal{M}}\times K}$ as a uniform distribution, respectively. Then, at each sampling step, the parameters are fed into the neural network to obtain the current estimation of $\hat{\mathbf{m}}_i$ in the following:
\begin{equation}
\label{equ:pred}
\mathbf{\hat{m}}_i=(\hat{\mathbf{x}}_i,\hat{\mathbf{v}}_i),\ \hat{\mathbf{x}}_i=\Phi(\theta_{i-1};t_i)^\mathbf{x},\hat{\mathbf{v}}_i\sim \text{Categorical}(\Phi(\theta_{i-1};t_i)^\mathbf{v}),
\end{equation} 
where $\text{Categorical}(\cdot)$ refers to sampling from the categorical distribution. 

Then, a noisy version $\hat{\mathbf{y}}_i$ is obtained by applying the sender distribution to the continuous and discrete variables, which is fed into the Bayesian update function $h$ to obtain the posterior beliefs $\theta_i$:
\begin{equation}
\begin{aligned}
        &p_U^{\mathbf{x}}(\mu_i|\theta_{i-1};t_i)=\mathop{\mathbb{E}}_{\hat{\mathbf{y}}_i^{\mathbf{x}}\sim \mathcal{N}(\hat{\mathbf{x}},(\alpha_i^{\mathbf{x}})^{-1}\mathbf{I})}\left[\frac{\mu_{i-1}\rho_{i-1}+\hat{\mathbf{y}}_i^{\mathbf{x}}\alpha_i^{\mathbf{x}}}{\rho_{i-1}+\alpha_i^{\mathbf{x}}}\right],\\
        &p_U^{\mathbf{v}}(\theta_i^{\mathbf{v}}|\theta_{i-1};t_i)=\mathop{\mathbb{E}}_{\hat{\mathbf{y}}_i^{\mathbf{v}}\sim \mathcal{N}(\beta_i^{\mathbf{v}}(K\mathbf{e}_{\hat{\mathbf{v}}_i}-1),\beta_i^{\mathbf{v}}K\mathbf{I})}\delta\left(\theta_i^{\mathbf{v}}-\frac{\exp(\hat{\mathbf{y}}_i^{\mathbf{v}})\theta_{i-1}^{\mathbf{v}}}{\sum_{k=1}^K\exp(\hat{\mathbf{y}}_i^{\mathbf{v}})(\theta_{i-1}^{\mathbf{v}})_k}\right).
\end{aligned}
\end{equation}
To enhance the sampling quality of molecules in SBDD, MolCRAFT \citep{qu2024molcraft} introduces a sampling process with noise reduction and back correction. Specifically, it bypasses the sampling of $\hat{\mathbf{v}}_i$ by directly plugging the probability $\Phi(\theta_{i-1};t_i)^\mathbf{v}$ into the sender distribution. In addition, it replaces prior predictions $\hat{\mathbf{m}}_0,\hat{\mathbf{m}}_1,\cdots,\hat{\mathbf{m}}_{i-1}$ with the most recent prediction $\hat{\mathbf{m}}_{i}$ and re-applies Bayesian updates along the trajectory using the additive property of accuracy in Eq. \ref{equ:add_acc} as follows:
\begin{equation}
\label{equ:update_molcraft}
\begin{aligned}
    &p_U^{\mathbf{x}}(\mu_i|\theta_{i-1};t_i)=\mathcal{N}(\mu_i|\gamma_i\Phi(\theta_{i-1};t_i)^\mathbf{x},\gamma_i(1-\gamma_i)\mathbf{I}),\\
    &p_U^{\mathbf{v}}(\theta_i^{\mathbf{v}}|\theta_{i-1};t_i)=\mathop{\mathbb{E}}_{\mathbf{y}_i^{\mathbf{v}}\sim \mathcal{N}(\beta_i^{\mathbf{v}}(K\Phi(\theta_{i-1};t_i)^{\mathbf{v}}-1),\beta_i^{\mathbf{v}}K\mathbf{I})}\delta(\theta_i^{\mathbf{v}}-\text{SoftMax}(\hat{\mathbf{y}}^{\mathbf{v}}_i)),
\end{aligned}
\end{equation}
where $\gamma_i=\beta_i^{\mathbf{x}}/(1-\beta_i^{\mathbf{x}})$.

More recently, MolJO \citep{qiu2025empower} introduces a regression model $\Phi_V$ to estimate the alignment scores of the molecule $\mathbf{m}$ based on the current posterior belief $\theta_{i-1}$. The gradients of the model are used to guide each sampling step as below (highlighted in red):
\begin{equation}
\label{equ:update_moljo}
\begin{aligned}
    &p_U^{\mathbf{x}}(\mu_i|\theta_{i-1};t_i)=\mathcal{N}\left(\mu_i\bigg|\gamma_i\Phi(\theta_{i-1};t_i)^\mathbf{x}\color{red}+\frac{\gamma_i(1-\gamma_i)}{\lambda}\cdot\frac{\partial\Phi_V(\theta_{i-1};t_i)}{\partial \mu_{i-1}}\color{black},\gamma_i(1-\gamma_i)\mathbf{I}\right)\\
    &p_U^{\mathbf{v}}(\theta_i^{\mathbf{v}}|\theta_{i-1};t_i)=\mathop{\mathbb{E}}_{\hat{\mathbf{y}}_i^{\mathbf{v}}\sim \mathcal{N}\left(\beta_i^{\mathbf{v}}\left[K\left(\Phi(\theta_{i-1};t_i)^{\mathbf{v}}\color{red}+\frac{1}{\lambda}\cdot\frac{\partial\Phi_V(\theta_{i-1};t_i)}{\partial \theta_{i-1}^{\mathbf{v}}}\color{black}\right)-1\right],\beta_i^{\mathbf{v}}K\mathbf{I}\right)}\delta(\theta_i^{\mathbf{v}}-\text{Softmax}(\hat{\mathbf{y}}^{\mathbf{v}}_i))
\end{aligned}
\end{equation}
For detailed justification of gradient guidance in BFN sampling, we refer readers to \citep{qiu2025empower}.

\textbf{Formulation of RL in the Context of BFN} We can accommodate BFN within the context of RL in Tab. \ref{tab:bfn_rl}.

\section{Proofs for propositions}
\label{sec:proof}
\subsection{Proof for optimality of gradient guidance \label{app:proof_gg}}
\begin{lemma}The transitional kernel in \rev{Eq.~\ref{equ:gg}} is a first-order approximation of the following:
\begin{equation}
\label{equ:trans}
p_T^V(\mathbf{s}_{i+1}|\mathbf{s}_i,\mathbf{a}_i)=\frac{p_T(\mathbf{s}_{i+1}|\mathbf{s}_i,\mathbf{a}_i)\exp(V_{\pi_{\text{ref}}}(\mathbf{s}_{i+1})/\lambda)}{\exp(V_{\pi_{\text{ref}}}(\mathbf{s}_{i})/\lambda)}
\end{equation}
\end{lemma}
\begin{proof}
    We begin by applying a first-order Taylor expansion to $\exp(V_{\pi_{\text{ref}}}(\mathbf{s}_{i+1}))$ around $\mathbf{s}_i$:
    \begin{equation}
    \label{equ:taylor_exp}
        \exp(V_{\pi_{\text{ref}}}(\mathbf{s}_{i+1})/\lambda)\approx\exp(V_{\pi_{\text{ref}}}(\mathbf{s}_{i})/\lambda)\cdot \exp(\nabla V_{\pi_{\text{ref}}}(\mathbf{s}_i)\cdot \Delta\mathbf{s}_i/\lambda).
    \end{equation}
    Recall in \rev{Eq.~\ref{equ:gg}} that $p^V_T(\mathbf{s}_{i+1}|\mathbf{s}_i,\mathbf{a}_i)\overset{\text{apx}}{\propto} p_T(\mathbf{s}_{i+1}|\mathbf{s}_i,\mathbf{a}_i)\exp(-E(\mathbf{s}_i)/\lambda)\exp(\Delta\mathbf{s}_i\nabla_{\mathbf{s}_i}\Phi_V(\mathbf{s}_i;t_i)/\lambda)$. If $\Phi_V$ learns to exactly predict $V_{\pi_{\text{ref}}}$, we can substitute the gradient term with Eq. \ref{equ:taylor_exp}, which leads to $p^V_T(\mathbf{s}_{i+1}|\mathbf{s}_i,\mathbf{a}_i)= p_T(\mathbf{s}_{i+1}|\mathbf{s}_i,\mathbf{a}_i)\exp(V_{\pi_{\text{ref}}}(\mathbf{s}_{i+1})/\lambda)/Z$. 
    
    Next, we calculate the denominator $Z$ using the soft Bellman equation \citep{haarnoja2017reinforcement}:
    \begin{equation}
\begin{aligned}
\label{equ:soft_bellman}
   Z=& \mathop{\mathbb{E}}_{\mathbf{s}_{i+1}\sim p_T(\cdot|\mathbf{s}_i,\mathbf{a}_i)}[\exp(V_{\pi_{\text{ref}}}(\mathbf{s}_{i+1})/\lambda)]\\&=\mathop{\mathbb{E}}_{\mathbf{s}_{i+1}\sim p_T(\cdot|\mathbf{s}_i,\mathbf{a}_i)} \left[\mathop{\mathbb{E}}_{\mathbf{m}\sim \pi_{\text{ref}}(\cdot|\mathbf{s}_{i+1})}[\exp( r(\mathbf{m})/\lambda)]\right]\\
    &=\mathop{\mathbb{E}}_{\mathbf{m}\sim \pi_{\text{ref}}(\cdot|\mathbf{s}_i)}[\exp(r(\mathbf{m})/\lambda)]\\&=\exp(V_{\pi_{\text{ref}}}(\mathbf{s}_i)/\lambda),
\end{aligned}
\end{equation}
which proves the lemma.
\end{proof}
\textbf{\rev{Proposition~\ref{prop:gg}}.} \textit{If $p_I$ is a Dirac distribution, then using the transition kernel $p_T^V$ in \rev{Eq.~\ref{equ:gg}} to perform sampling in \rev{Eq.~\ref{equ:stepwise_policy}} is equivalent to sampling from the optimal policy $\pi^*$ in \rev{Eq.~\ref{equ:soft_optimal_policy}}. Furthermore, the normalizing factor $\lambda$ corresponds exactly with the hyperparameter $\alpha$.}

\begin{proof}
Given $p_I(\mathbf{s}_0)=\delta(\mathbf{s}_0-\hat{\mathbf{s}}_0)$, we obtain $V_{\pi_{\text{ref}}}(\hat{\mathbf{s}}_0)=\lambda \log \mathbb{E}_{\mathbf{m}\sim \pi_{\text{ref}}}\exp(r(\mathbf{m})/\lambda)$ by definition. We denote the marginal distribution along the sampling trajectory with gradient guidance as $\pi_{\text{GG}}(\mathbf{m})$,  and calculate it by induction in \rev{Eq.~\ref{equ:stepwise_policy}}:
\begin{equation}
\label{equ:proof_gg}
\begin{aligned}
    \pi_{\text{GG}}(\mathbf{m})&=\mathop{\mathbb{E}}_{\mathbf{s}_0\sim p_I}[\pi_{\text{GG}}(\mathbf{m|\mathbf{s}}_0)]=\pi_{\text{GG}}(\mathbf{m|\mathbf{\hat{s}}}_0)
    \\&=\mathop{\mathbb{E}}_{\mathbf{s}_{1}\sim p^V_T(\cdot|\hat{\mathbf{s}}_0,\mathbf{a}_0)}[\pi_{\text{GG}}(\mathbf{m}|\mathbf{s}_{1})]\\
    &=\mathop{\mathbb{E}}_{\mathbf{s}_{1}\sim p_T(\cdot|\hat{\mathbf{s}}_0,\mathbf{a}_0)}\left[\frac{\exp(V_{\pi_{\text{ref}}}(\mathbf{s}_{1})/\lambda)}{\exp(V_{\pi_{\text{ref}}}(\hat{\mathbf{s}}_0)/\lambda)}\cdot \pi_{\text{GG}}(\mathbf{m}|\mathbf{s}_{1})\right]\\
    &=\mathop{\mathbb{E}}_{\mathbf{s}_{1}\sim p_T(\cdot|\mathbf{\hat{s}}_0,\mathbf{a}_0)}\left[\frac{\exp(V_{\pi_{\text{ref}}}(\mathbf{s}_{1})/\lambda)}{\exp(V_{\pi_{\text{ref}}}(\hat{\mathbf{s}}_0)/\lambda)}\cdot \mathop{\mathbb{E}}_{\mathbf{s}_{2}\sim p_T(\cdot|\mathbf{s}_{1},\mathbf{a}_{1})}\left[\frac{\exp(V_{\pi_{\text{ref}}}(\mathbf{s}_{2})/\lambda)}{\exp(V_{\pi_{\text{ref}}}(\mathbf{s}_{1})/\lambda)}\cdot\pi_{\text{GG}}(\mathbf{m}|\mathbf{s}_2)\right]\right]\\
    &=\mathop{\mathbb{E}}_{\mathbf{s}_{1},\mathbf{s}_2\sim p_T}\left[\frac{\exp(V_{\pi_{\text{ref}}}(\mathbf{s}_{2})/\lambda)}{\exp(V_{\pi_{\text{ref}}}(\hat{\mathbf{s}}_0)/\lambda)}\cdot\pi_{\text{GG}}(\mathbf{m}|\mathbf{s}_{2})\right]\\
    &=\mathop{\mathbb{E}}_{\mathbf{s}_{1},\mathbf{s}_2 \cdots,\mathbf{s}_N\sim p_T}\left[\frac{\exp(V_{\pi_{\text{ref}}}(\mathbf{s}_{N})/\lambda)}{\exp(V_{\pi_{\text{ref}}}(\hat{\mathbf{s}}_0)/\lambda)}\cdot \pi_{\text{GG}}(\mathbf{m}|\mathbf{s}_{N})\right]\quad \text{(applying induction until $\mathbf{s}_N$)}\\
    &=\mathop{\mathbb{E}}_{\mathbf{s}_{1},\mathbf{s}_2 \cdots,\mathbf{s}_N\sim p_T}\left[\frac{\exp(r(\mathbf{m})/\lambda)}{\exp(V_{\pi_{\text{ref}}}(\hat{\mathbf{s}}_0)/\lambda)}\cdot p_O(\mathbf{m}|\mathbf{s}_N)\right]\\
    &=\frac{\exp(r(\mathbf{m})/\lambda)}{\exp(V_{\pi_{\text{ref}}}(\hat{\mathbf{s}}_0)/\lambda)}\mathop{\mathbb{E}}_{\mathbf{s}_{1},\mathbf{s}_2 \cdots,\mathbf{s}_N\sim p_T}[p_O(\mathbf{m}|\mathbf{s}_N)]\\
    &=\frac{\exp(r(\mathbf{m})/\lambda)\pi_{\text{ref}}(\mathbf{m})}{\mathop{\mathbb{E}}_{\mathbf{m}\sim \pi_{\text{ref}}}\exp(r(\mathbf{m})/\lambda)},
\end{aligned}
\end{equation}
where substituting $\lambda$ with $\alpha$ yields \rev{Eq.~\ref{equ:soft_optimal_policy}}.
\end{proof}
Notably, BFNs initialize $\mathbf{s}_0$ as a constant value, indicating that $p_I$ is indeed a Dirac distribution. For diffusion and flow matching models that rely on Gaussian priors, we have the following corollary:

\textbf{Corollary 1.} \textit{If $p_I'(\mathbf{s}_0)\propto p_I(\mathbf{s}_0)\exp(V_{\pi_{\text{ref}}}(\mathbf{s}_0)/\lambda)$, then sampling from $p_I'$ with the transition kernel $p_T^V$ is equivalent to sampling from the optimal policy $\pi^*$.}

The corollary can be proved as follows:
\begin{equation}
\begin{aligned}
    \pi_{\text{GG}}(\mathbf{m})&=\mathop{\mathbb{E}}_{\mathbf{s}_0\sim p_I'}[\pi_{\text{GG}}(\mathbf{m}|\mathbf{s}_0)]\\
    &=\mathop{\mathbb{E}}_{\mathbf{s}_0\sim p_I}\left[\frac{\exp(V_{\pi_{\text{ref}}}(\mathbf{s}_0)/\lambda)}{\mathbb{E}_{\mathbf{s}_0\sim p_I}[\exp(V_{\pi_{\text{ref}}}(\mathbf{s}_0)/\lambda)]}\cdot \pi_{\text{GG}}(\mathbf{m}|\mathbf{s}_0)\right]\\
    &=\frac{1}{\mathop{\mathbb{E}}_{\mathbf{m}\sim \pi_{\text{ref}}}\exp(r(\mathbf{m})/\lambda)}\cdot \mathop{\mathbb{E}}_{\mathbf{s}_0\sim p_I}\left[\exp(V_{\pi_{\text{ref}}}(\mathbf{s}_0)/\lambda)\cdot \pi_{\text{GG}}(\mathbf{m}|\mathbf{s}_0)\right]\\
    &=\frac{\exp(r(\mathbf{m})/\lambda)\pi_{\text{ref}}(\mathbf{m})}{\mathop{\mathbb{E}}_{\mathbf{m}\sim \pi_{\text{ref}}}\exp(r(\mathbf{m})/\lambda)}\quad (\text{Applying induction in Eq. \ref{equ:proof_gg}})
    \end{aligned}
\end{equation}
In practice, we can use $\Phi_V(\mathbf{s}_0;t=0)$ to approximate $V_{\pi_{\text{ref}}}(\mathbf{s}_0)$ and sample $\mathbf{s}_0\sim p_I'$ by importance sampling.

\subsection{Proof for optimality of reward conditioning and gradient-free guidance \label{app:proof_gfg}}
\begin{assumption}
\label{assump:gfg}
For two states $\mathbf{s}_i$ and $\mathbf{s}'_i$ at step $i$, if $V_{\pi_{\text{ref}}}(\mathbf{s}_i)\ge V_{\pi_{\text{ref}}}(\mathbf{s}'_i)$, then the likelihood of achieving a sufficiently high reward $R$ under the reference policy $\pi_{\text{ref}}$ satisfies $p(R|\mathbf{s}_i)\ge p(R|\mathbf{s}'_i)$.
\end{assumption}

\paragraph{\rev{Empirical check of Assumption~\ref{assump:gfg}.}}
\rev{At each of two sampling times, we evaluated 160 intermediate states from eight pockets. For each state, we split 30 reference-policy rollouts into two groups of 15. One group estimated the soft value, $\lambda\log\mathbb{E}[\exp(r/\lambda)]$ with $\lambda=1/30$, and the other estimated the probability of reaching the training-set 90th percentile for the same reward. We then exchanged the groups. We computed the rank correlation after centering ranks within pocket, trajectory source, and split. States with higher estimated soft values tended to reach the high-reward threshold more often at both times (Table~\ref{tab:tail_correlation}).}

\begin{table}[!tp]
\color{RevisionBlue}\centering
\caption{Rank correlation between estimated soft value and high-reward probability. Brackets give 95\% intervals from 5,000 bootstrap resamples of the eight pockets. Each composite reward averages its listed normalized components.}
\label{tab:tail_correlation}
\begin{tabular}{lcc}
\toprule
Reward & $t=0.6$ & $t=0.8$ \\
\midrule
Affinity & 0.522 [0.281, 0.733] & 0.513 [0.277, 0.718] \\
Affinity and SA & 0.540 [0.406, 0.636] & 0.596 [0.451, 0.703] \\
Affinity, SA and QED & 0.544 [0.359, 0.676] & 0.558 [0.338, 0.716] \\
\bottomrule
\end{tabular}
\end{table}

For notational convenience, we define the induced transition distribution of a policy $\Phi$ as
    $\hat{\pi}_\Phi(\mathbf{s}_{i+1}|\mathbf{s}_i)=\mathop{\mathbb{E}}_{\mathbf{a}_i\sim \Phi(\cdot|,\mathbf{s}_i,t_i)}[p_T(\mathbf{s}_{i+1}|\mathbf{s}_i,\mathbf{a}_i)]$. By Bayes' rule, the optimal conditional distribution satisfies:
\begin{equation}
\label{equ:cond}
\hat{\pi}_{\text{opt}}(\mathbf{s}_{i+1}|R,\mathbf{s}_i)\propto \hat{\pi}_{\text{ref}}(\mathbf{s}_{i+1}|\mathbf{s}_i)p(R|\mathbf{s}_{i+1})
\end{equation}
The training objective of the conditional model $\Phi_P$ is to minimize the KL-divergence between $\hat{\pi}_{\text{opt}}$ and $\hat{\pi}_{{\Phi}_P}$, and at convergence we have $\hat{\pi}_{{\Phi}_P}=\hat{\pi}_{\text{opt}}$.

Recalling gradient-free guidance in \rev{Eq.~\ref{equ:gfg}}, \textit{i.e.}, \rev{$\tilde{\mathbf{a}}_i=(1+w)\Phi_P(\mathbf{s}_i|R;t_i)-w\Phi_{\text{ref}}(\mathbf{s}_i;t_i)$, we write the ideal guided transition at guidance weight $w\ge 0$ as follows \citep{ho2021classifier}. The superscript $(w)$ indexes the guided kernel:}
\begin{equation}
\label{equ:guide_weight}
    \hat{\pi}_{\Phi_P}^{\rev{(w)}}(\mathbf{s}_{i+1}|R,\mathbf{s}_i)\propto \hat{\pi}_{\Phi_P}(\mathbf{s}_{i+1}|R,\mathbf{s}_i)^{\rev{1+w}}\hat{\pi}_{\text{ref}}(\mathbf{s}_{i+1}|\mathbf{s}_i)^{\rev{-w}}
\end{equation}

Combining Eq. \ref{equ:cond} and Eq. \ref{equ:guide_weight} we obtain:
\begin{equation}
\label{equ:gfg_form}
\begin{aligned}
    &\hat{\pi}_{\Phi_P}^{\rev{(w)}}(\mathbf{s}_{i+1}|R,\mathbf{s}_i)=\hat{\pi}_{\text{ref}}(\mathbf{s}_{i+1}|\mathbf{s}_i)p(R|\mathbf{s}_{i+1})^{\rev{1+w}}/Z',\\&Z'=\mathop{\mathbb{E}}_{\mathbf{s}_{i+1}\sim \hat{\pi}_{\text{ref}}(\cdot|\mathbf{s}_i)}p(R|\mathbf{s}_{i+1})^{\rev{1+w}}.
\end{aligned}
\end{equation}

\begin{lemma}
    The following inequality holds for any monotonic increasing function $f:\mathbb{R}\rightarrow \mathbb{R}$ and \rev{$w\ge 0$}:
    \begin{equation}
        \label{equ:policy_inequ}
        \mathop{\mathbb{E}}_{\mathbf{s}_{i+1}\sim \hat{\pi}_{{\Phi}_P}^{\rev{(w)}}(\cdot|\mathbf{s}_i)}f(V_{\pi_{\text{ref}}}(\mathbf{s}_{i+1}))\ge \mathop{\mathbb{E}}_{\mathbf{s}_{i+1}\sim \hat{\pi}_{\text{ref}}(\cdot|\mathbf{s}_i)}f(V_{\pi_{\text{ref}}}(\mathbf{s}_{i+1})),
    \end{equation}
\end{lemma}
\begin{proof}
    We first define $g(\mathbf{s}_{i+1})=p(R|\mathbf{s}_{i+1})^{\rev{1+w}}/Z'$ which is a monotonic increasing with respect to $V_{\pi_{\text{ref}}}$ by Assumption \ref{assump:gfg} satisfying $\mathop{\mathbb{E}}_{\mathbf{s}_{i+1}\sim \pi_{\text{ref}}(\cdot|\mathbf{s}_i)}g(\mathbf{s}_{i+1})=1$. Then, we have:
    \begin{equation}
    \begin{aligned}
       & \mathop{\mathbb{E}}_{\mathbf{s}_{i+1}\sim \hat{\pi}_{{\Phi}_P}^{\rev{(w)}}(\cdot|\mathbf{s}_i)}f(V_{\pi_{\text{ref}}}(\mathbf{s}_{i+1}))- \mathop{\mathbb{E}}_{\mathbf{s}_{i+1}\sim \hat{\pi}_{\text{ref}}(\cdot|\mathbf{s}_i)}f(V_{\pi_{\text{ref}}}(\mathbf{s}_{i+1}))\\
       &=\mathop{\mathbb{E}}_{\mathbf{s}_{i+1}\sim \hat{\pi}_{\text{ref}}(\cdot|\mathbf{s}_i)}[g(\mathbf{s}_{i+1})f(V_{\pi_{\text{ref}}}(\mathbf{s}_{i+1}))]- \mathop{\mathbb{E}}_{\mathbf{s}_{i+1}\sim \hat{\pi}_{\text{ref}}(\cdot|\mathbf{s}_i)}f(V_{\pi_{\text{ref}}}(\mathbf{s}_{i+1})) \quad \text{(Plugging Eq. \ref{equ:gfg_form})}\\
       &=\mathop{\mathbb{E}}_{\mathbf{s}_{i+1}\sim \hat{\pi}_{\text{ref}}(\cdot|\mathbf{s}_i)}[f(V_{\pi_{\text{ref}}}(\mathbf{s}_{i+1}))(g(\mathbf{s}_{i+1})-1)]\\
        &=\mathop{\mathbb{E}}_{\mathbf{s}_{i+1}\sim \hat{\pi}_{\text{ref}}(\cdot|\mathbf{s}_i)}\left[f(V_{\pi_{\text{ref}}}(\mathbf{s}_{i+1}))\left(g(\mathbf{s}_{i+1})-\mathop{\mathbb{E}}_{\mathbf{s}'_{i+1}\sim \hat{\pi}_{\text{ref}}(\cdot|\mathbf{s}_i)}g(\mathbf{s}'_{i+1})\right)\right]\\
        &=\frac{1}{2}\mathop{\mathbb{E}}_{\mathbf{s}_{i+1},\mathbf{s}'_{i+1}\sim \hat{\pi}_{\text{ref}}(\cdot|\mathbf{s}_i)}\left[2f(V_{\pi_{\text{ref}}}(\mathbf{s}_{i+1}))g(V_{\pi_{\text{ref}}}(\mathbf{s}_{i+1}))-2f(V_{\pi_{\text{ref}}}(\mathbf{s}_{i+1}))g(V_{\pi_{\text{ref}}}(\mathbf{s}'_{i+1}))\right]\\
        &=\frac{1}{2}\mathop{\mathbb{E}}_{\mathbf{s}_{i+1},\mathbf{s}'_{i+1}\sim \hat{\pi}_{\text{ref}}(\cdot|\mathbf{s}_i)}\left[(f(V_{\pi_{\text{ref}}}(\mathbf{s}_{i+1}))-f(V_{\pi_{\text{ref}}}(\mathbf{s}'_{i+1})))(g(V_{\pi_{\text{ref}}}(\mathbf{s}_{i+1}))-g(V_{\pi_{\text{ref}}}(\mathbf{s}'_{i+1})))\right]\\&\ge 0,\quad \quad \text{(both $f$ and $g$ are monotonic increasing functions over $V_{\pi_{\text{ref}}}$)}
    \end{aligned}
    \end{equation}
    which proves the inequality.
\end{proof}

\textbf{\rev{Proposition~\ref{prop:gfg}}.} \textit{For \rev{$w\ge 0$}, using $\tilde{\mathbf{a}}_i$ in \rev{Eq.~\ref{equ:gfg}} to perform sampling in \rev{Eq.~\ref{equ:stepwise_policy}} is an improved policy over $\pi_{\text{ref}}$, with $w$ balancing reward maximization and adherence to the reference policy.}
\begin{proof}
    Formally, $\pi_{\Phi_P}^{\rev{(w)}}$ is an improved policy over $\pi_{\text{ref}}$ if:
    \begin{equation}
    \label{equ:policy_opt}
    \mathop{\mathbb{E}}_{\mathbf{m}\sim \pi_{\Phi_P}^{\rev{(w)}}(\cdot|\mathbf{s}_0)}[\exp(r(\mathbf{m})/\lambda)]\ge \mathop{\mathbb{E}}_{\mathbf{m}\sim \pi_{\text{ref}}(\cdot|\mathbf{s}_0)}[\exp(r(\mathbf{m})/\lambda)],
    \end{equation}
    holds for arbitrary $s_0\in \mathcal{S}$.
    
    To prove the inequality, we first define a monotonic increasing function $f(x)=\exp(x/\lambda)$ in Eq. \ref{equ:policy_inequ}, which gives:
    \begin{equation}
    \label{equ:value_inequ}
        \mathop{\mathbb{E}}_{\mathbf{s}_{i+1}\sim \hat{\pi}_{{\Phi}_P}^{\rev{(w)}}(\cdot|\mathbf{s}_i)}\exp(V_{\pi_{\text{ref}}}(\mathbf{s}_{i+1})/\lambda)\ge \mathop{\mathbb{E}}_{\mathbf{s}_{i+1}\sim \hat{\pi}_{\text{ref}}(\cdot|\mathbf{s}_i)}\exp(V_{\pi_{\text{ref}}}(\mathbf{s}_{i+1})/\lambda)=\exp(V_{\pi_{\text{ref}}}(\mathbf{s}_{i})/\lambda),
    \end{equation}
    using the soft Bellman Equation in Eq. \ref{equ:soft_bellman}.
    
    Suppose $p_O$ is a deterministic sampler that chooses the atom type based on the maximum predicted probability, we directly have $\mathbb{E}_{\mathbf{m}\sim \pi_{\Phi_P}^{\rev{(w)}}(\cdot|\mathbf{s}_N)}[\exp(r(\mathbf{m})/\lambda)]=\mathbb{E}_{\mathbf{m}\sim \pi_{\text{ref}}(\cdot|\mathbf{s}_N)}[\exp(r(\mathbf{m})/\lambda)]$. Then, assume that $\mathbb{E}_{\mathbf{m}\sim \pi_{\Phi_P}^{\rev{(w)}}(\cdot|\mathbf{s}_i)}[\exp(r(\mathbf{m})/\lambda)]\ge \mathbb{E}_{\mathbf{m}\sim \pi_{\text{ref}}(\cdot|\mathbf{s}_i)}[\exp(r(\mathbf{m})/\lambda)]$ holds for arbitrary $i \in \{K, K+1,\cdots, N\}$, we have the following:
    \begin{equation}
    \begin{aligned}
        \mathop{\mathbb{E}}_{\mathbf{m}\sim \pi_{\Phi_P}^{\rev{(w)}}(\cdot|\mathbf{s}_{K-1})}[\exp(r(\mathbf{m})/\lambda)]&=\mathop{\mathbb{E}}_{\mathbf{m}\sim \pi_{\Phi_P}^{\rev{(w)}}(\cdot|\mathbf{s}_{K}),\mathbf{s}_K\sim \hat{\pi}_{\Phi_P}^{\rev{(w)}}(\cdot|\mathbf{s}_{K-1})}[\exp(r(\mathbf{m})/\lambda)]\\
        &\ge \mathop{\mathbb{E}}_{\mathbf{m}\sim \pi_{\text{ref}}(\cdot|\mathbf{s}_{K}),\mathbf{s}_K\sim \hat{\pi}_{\Phi_P}^{\rev{(w)}}(\cdot|\mathbf{s}_{K-1})}[\exp(r(\mathbf{m})/\lambda)]\\
        &=\mathop{\mathbb{E}}_{\mathbf{s}_K\sim \hat{\pi}_{\Phi_P}^{\rev{(w)}}(\cdot|\mathbf{s}_{K-1})}[\exp(V_{\pi_{\text{ref}}}(\mathbf{s}_K))/\lambda)]\\
        &\ge \exp(V_{\pi_{\text{ref}}}(\mathbf{s}_{K-1})/\lambda)\qquad \qquad \text{(Plugging Eq. \ref{equ:value_inequ})}\\
        &=\mathbb{E}_{\mathbf{m}\sim \pi_{\text{ref}}(\cdot|\mathbf{s}_{K-1})}[\exp(r(\mathbf{m})/\lambda)],
    \end{aligned}
    \end{equation}
    which proves Eq. \ref{equ:policy_opt} with mathematical induction.

    In addition, Eq. \ref{equ:gfg_form} reveals that a larger $w$ places more probability mass on high-value states, \rev{while $w=0$ recovers the conditional policy.} Thus, $w$ provides a natural choice to balance reward maximization and adherence to $\pi_{\text{ref}}$.
\end{proof}

\section{Implementation details \label{app:tech_details}}
\begin{algorithm}
\caption{Iterative Reinforcement Learning}\label{alg:train}
  \begin{algorithmic}
    \setstretch{0.9}
    \STATE {\bfseries Input:} Reference dataset $\mathcal{D}$, number of rounds $R$, training steps $M$, number of samples $N_K$, filtering function $F$, reward function $r$, noise parameters $\sigma_1, \beta_1$, sampling hyperparameters $\mathbf{h}$
    \STATE $\mathcal{D}^{(0)}\gets \mathcal{D}$
    \FOR {$i=0 \text{ to } R$}
        \IF {$i>0$}
            \STATE $\Phi_P^{(i)}\gets \Phi_P^{(i-1)}, \Phi_V^{(i)}\gets\Phi_V^{(i-1)}$
        \ENDIF
        \FOR {$\text{Step}=0 \text{ to } M$}
            \STATE $(\mathbf{m}, \mathbf{p}, R)\sim \mathcal{D}^{(i)},j\sim U(1,\hat{N}), t=\frac{j-1}{\hat{N}}$
            \STATE $\mu \sim p_F^{\mathbf{x}}(\mu|\mathbf{x};\beta^\mathbf{x}(t)=\sigma_1^{-2t}-1), \theta^{\mathbf{v}}=p_F^{\mathbf{v}}(\theta^{\mathbf{v}}|\mathbf{v};\beta^{\mathbf{v}}(t)=t^2\beta_1)$
            \STATE $\hat{V}\gets \Phi_V^{(i)}(\mu,\theta^{\mathbf{v}},\mathbf{p},t), (\hat{\mathbf{x}},\hat{\mathbf{v}})=\Phi_P^{(i)}(\mu,\theta^{\mathbf{v}},\mathbf{p},t,R)$
            \STATE $\mathcal{L}_V\gets|\hat{V}-R|,\mathcal{L}_P\gets\mathcal{L}_c+\mathcal{L}_d$ in Eq. \ref{equ:bfn_loss_c}
 and Eq. \ref{equ:bfn_loss_d}
            \STATE $\Phi_V^{(i)}\gets\text{Optimize}(\Phi_V^{(i)},\mathcal{L}_V),\Phi_P^{(i)}\gets \text{Optimize}(\Phi_P^{(i)},\mathcal{L}_P)$
        \ENDFOR
        \STATE $\mathcal{D}^{(i+1)}\gets\mathcal{D}^{(i)}$
        \FOR {$(\mathbf{m},\mathbf{p},r)\in \mathcal{D}$}
            \FOR {$k=1 \text{ to } N_K$}
                \STATE $\mathbf{\hat{m}}=(\hat{\mathbf{x}},\hat{\mathbf{v}})\sim \text{Sample}(\mathbf{p},\Phi_V^{(i)},\Phi_P^{(i)},\Phi_{\text{ref}},\mathbf{h})$
                \IF {$F(\hat{\mathbf{m}})=1$}
                    \STATE $\mathcal{D}^{(i+1)}\gets \mathcal{D}^{(i+1)}\cup \{(\mathbf{\hat{m}},\mathbf{p},r(\mathbf{\hat{m}}))\}$
                \ENDIF
            \ENDFOR
        \ENDFOR
    \ENDFOR
    \STATE {\bfseries Return:} $\Phi_V^{(R)},\Phi_P^{(R)}$
  \end{algorithmic}
\end{algorithm}
\textbf{Featurization.} For each protein atom, the feature vector $\mathbf{v}_i^{\mathcal{P}}$ involves a one-hot encoding of the atom type (H, C, N, O, S, Se), a 20-dimensional one-hot encoding of the amino acid type, and a binary indicator specifying whether the atom belongs to the protein backbone. For each ligand atom, the input feature $\mathbf{v}_i^{\mathcal{M}}$ is a 13-dimensional one-hot vector indicating the atom type (H, C, N, O, F, P, S, Cl) and if the atom is located within an aromatic ring. For the reward-conditioning model $\Phi_P$, we concatenate the ligand atom feature with additional extra dimensions corresponding to the normalized values for Vina Score, QED, and SA, depending on the reward formulation. 
 
\textbf{Model architecture.} Following MolCRAFT \citep{qu2024molcraft}, we adopt PosNet3D \citep{guan2023decompdiff}, an SE(3)-equivariant network as the backbone for $\Phi_V$ and $\Phi_P$. At the $l$-th layer, a protein-ligand graph $\mathcal{G}=(\mathcal{V},\mathcal{E})$ is constructed on the fly by connecting each atom to its k-nearest neighbors. For each edge $(i,j)\in \mathcal{E}$, the edge features $\mathbf{e}_{ij}$ consist of the outer products of the distance embedding obtained by expanding the Euclidean distance between two atoms using radial basis functions, and a 4-dimensional one-hot vector indicating the edge type (protein-protein, protein-ligand, ligand-protein, or ligand-ligand). Then, the atom features $\mathbf{h}^{(l)}$ and coordinates $\mathbf{x}^{(l)}$ are updated as follows via message-passing:
\begin{equation}
\begin{aligned}
        &\mathbf{h}_{i}^{(l+1)}=\mathbf{h}_i^{(l)}+\sum_{j\in \mathcal{N}(i)}f_\phi\left(d_{ij},\mathbf{h}_i^{(l)},\mathbf{h}_j^{(l)},\mathbf{e}_{ij},t\right),\\
        &\mathbf{x}_{i}^{(l+1)}=\mathbf{x}_i^{(l)}+\sum_{j\in \mathcal{N}(i)}(\mathbf{x}_i^{(l)}-\mathbf{x}_j^{(l)})g_\varphi\left(d_{ij},\mathbf{h}_i^{(l+1)},\mathbf{h}_j^{(l+1)},\mathbf{e}_{ij},t\right)\ \text{for ligand atoms},
\end{aligned}
\end{equation}
where $\mathcal{N}(i)$ is the set of neighboring nodes of $i$ in $\mathcal{G}$, $d_{ij}=\|\mathbf{x}_i^{(l)}-\mathbf{x}_j^{(l)}\|_2$ is the Euclidean distance between atoms $i$ and $j$, and $f_\phi,g_\varphi$ are attention blocks that use $\mathbf{h}_i^{(l)}$ as queries and $[d_{ij},\mathbf{h}_i^{(l)},\mathbf{h}_j^{(l)},\mathbf{e}_{ij},t]$ as keys and values. For the first layer, the inputs are defined as $\mathbf{x}^{(0)}=[\mu,\mathbf{x}^{\mathcal{P}}]$, $\mathbf{h}^{(0)}=\text{Linear}([\theta^{\mathbf{v}},\mathbf{v}^{\mathcal{P}},t])$. For the value model $\Phi_V$, the scalar output is obtained by averaging the outputs from a two-layer MLP, \textit{i.e.}, $V=\frac{1}{N_{\mathcal{M}}}\sum_{i=1}^{N_\mathcal{M}}\text{MLP}(\mathbf{h}_i^{(L)})$. For the policy model $\Phi_P$, the predicted coordinates are directly taken from $\mathbf{x}^{(L)}$, while the atom types are predicted by a linear classifier $\mathbf{\hat{v}}=\text{SoftMax}(\text{Linear}(\mathbf{h}^{(L)}))$.

\textbf{Reward formulation.} Following MolJO \citep{qiu2025empower} and TacoGFN \citep{shen2024target}, the reward functions $r_1(\mathbf{m})$, $r_2(\mathbf{m})$, and $r_3(\mathbf{m})$ are formulated as a combination of the following:
\begin{equation}
\begin{aligned}
    &\text{Affinity}_\text{norm}=-\frac{\text{Clip}(\text{Vina\_Score}(\mathbf{m}),-16,-1)+1}{15},\\&\text{QED}_\text{norm}=\frac{\text{QED}(\mathbf{m})-0.01}{0.95},\\& \text{SA}_\text{norm}=\frac{\text{SA}(\mathbf{m})-0.17}{0.83},\\
    &r_1(\mathbf{m})=[\text{Affinity}_\text{norm}],\ r_2(\mathbf{m})=[\text{Affinity}_\text{norm},\text{SA}_\text{norm}],\\& r_3(\mathbf{m})=[\text{Affinity}_\text{norm},\text{QED}_\text{norm},\text{SA}_\text{norm}]
\end{aligned}
\end{equation}
where $\text{Clip}(\cdot,\cdot,\cdot)$ is the clipping operation.

\textbf{Training.} At the $i$-th iteration, we sample molecules and pockets within the dataset $\mathcal{D}_i$ with equal probability and apply $p_F$ to generate noisy inputs. The value and policy models $\Phi_V^{(i)}$ and $\Phi_P^{(i)}$ are initialized by the checkpoints obtained in the previous iteration. Then, we use the mean absolute error (MAE) loss $\mathcal{L}_{\text{MAE}}=|\Phi_V^{(i)}(\theta_t)-r(\mathbf{m})|$ to optimize $\Phi_V^{(i)}$ and use $\mathcal{L}_c+\mathcal{L}_d$ from Eq. \ref{equ:bfn_loss_c} and Eq. \ref{equ:bfn_loss_d} to optimize $\Phi_P^{(i)}$. After training, we sample $N_K$ candidates per training pocket and filter duplicates whose Tanimoto similarity of Morgan fingerprints is greater than 0.6 with previous samples. Then, we remove incomplete and PB-invalid \citep{buttenschoen2024posebusters} molecules, calculate the reward scores for the remaining molecules, and add them to the training set $\mathcal{D}_{i+1}$. \rev{With 100K training poses at round 0 and $N_K=8$ candidates per pocket per round, the cumulative training set grows to approximately 826K samples after round 1 and 1.4M after round 2.} A detailed procedure is presented in Algorithm \ref{alg:train}.

\begin{algorithm}[htpb]
\caption{Sampling with Mixed Guidance and Noise Reduction}\label{alg:sample}
\begin{algorithmic}
    \STATE {\bfseries Input:} Pocket $\mathbf{p}$, value model $\Phi_V$, conditional policy model $\Phi_P$, reference model $\Phi_{\text{ref}}$, sampling steps $N$, atom feature dimension $K$, switch point $\tau$, guidance weights $\lambda, w$, noise parameters $\sigma_1, \beta_1$, noise reduction factor $\epsilon$, number of optimization objectives $d$
    \STATE $\mu_0\gets \mathbf{0},\theta_0^{\mathbf{v}}\gets [1/K]_{N_{\mathcal{M}}\times K},r\gets [1]_d$
    \FOR {$i=0 \text{ to } N-1$}
        \STATE $t\gets \frac{i}{N},\gamma(t)\gets 1-\sigma_1^{2t},\beta(t)\gets \beta_1t^2$ 
        \STATE $(\hat{\mathbf{x}},\hat{\mathbf{v}})\gets \Phi_P(\mu_i,\theta_i^{\mathbf{v}},\mathbf{p},r,t)$
        \IF {$i\le \lfloor\tau N\rfloor$}
            \STATE $(\mathbf{\hat{x}}_{\text{ref}},\mathbf{\hat{v}}_{\text{ref}})\gets\Phi_{\text{ref}}(\mu_i,\theta_i^{\mathbf{v}},\mathbf{p},t)$
            \STATE \rev{$\hat{\mathbf{x}}\gets \hat{\mathbf{x}}+w\gamma(t)(\hat{\mathbf{x}}-\hat{\mathbf{x}}_{\text{ref}})$}
            \STATE \rev{$\hat{\mathbf{v}}\gets \hat{\mathbf{v}}+w(\hat{\mathbf{v}}-\hat{\mathbf{v}}_{\text{ref}})$}
            \STATE $\mu_{i+1}\sim \mathcal{N}(\gamma(t)\mathbf{\hat{x}},\epsilon^2 \gamma(t)(1-\gamma(t))\mathbf{I})$
            \STATE $\mathbf{y}^{\mathbf{v}}\sim \mathcal{N}(\beta(t)(K\mathbf{\hat{v}}-1),\epsilon^2\beta(t)K\mathbf{I})$
            \STATE $\theta_{i+1}^{\mathbf{v}}\gets\text{SoftMax}(\mathbf{y}^{\mathbf{v}})$
        \ELSE
            \STATE $(\mathbf{g}_\mu,\mathbf{g}_{\mathbf{v}})\gets\left(-\frac{1}{d}\sum_{j=1}^d\left(\frac{\partial \Phi_V(\mu_{i},\theta_{i}^{\mathbf{v}},\mathbf{p},t)}{\partial \mu_i}\right)_j,-\frac{1}{d}\sum_{j=1}^d\left(\frac{\partial \Phi_V(\mu_{i},\theta_{i}^{\mathbf{v}},\mathbf{p},t)}{\partial \theta_i^{\mathbf{v}}}\right)_j\right)$
            \STATE $\mu_{i+1}\sim \mathcal{N}(\gamma(t)(\mathbf{\hat{x}}+\mathbf{g}_\mu/\lambda),\sigma^2 \gamma(t)(1-\gamma(t))\mathbf{I})$
            \STATE $\mathbf{y}^{\mathbf{v}}\sim \mathcal{N}(\beta(t)(K\mathbf{\hat{v}}-1+K\mathbf{g}_{\mathbf{v}}/\lambda),\sigma^2\beta(t)K\mathbf{I})$
            \STATE $\theta_{i+1}^{\mathbf{v}}\gets\text{SoftMax}(\mathbf{y}^{\mathbf{v}})$
        \ENDIF
    \ENDFOR
    \STATE $t\gets 1,(\hat{\mathbf{x}},\hat{\mathbf{v}})\gets \Phi_P(\mu_{N-1},\theta_{N-1}^{\mathbf{v}},\mathbf{p},r,t)$
    \STATE $\mathbf{\hat{v}}\gets \text{argmax}(\mathbf{\hat{v}})$
    \STATE {\bfseries Return:} $\mathbf{\hat{x}},\mathbf{\hat{v}}$
\end{algorithmic}
\end{algorithm}
\textbf{Sampling.} We set the prior belief $\theta_0$ as $\mu_0=\mathbf{0}$ and $\theta_0^{\mathbf{v}}=[1/K]_{N_{\mathcal{M}}\times K}$ and perform $N$ sampling steps. For the first $M=\lfloor\tau N\rfloor$ steps, we calculate the predictions from both the policy model $\Phi_{P}$ and the reference model $\Phi_{\text{ref}}$, the latter initialized from the official checkpoint of MolCRAFT \citep{qu2024molcraft}. \rev{At the policy level the guided prediction is $(1+w)\Phi_P-w\Phi_{\text{ref}}$. In the mixed sampler, the categorical update adds $w$ times the conditional--reference difference to the conditional type prediction.} For the remaining $N-M$ steps, we calculate the gradients of $\Phi_V$ and combine them with the predictions from $\Phi_P$ to perform a Bayesian update using Eq. \ref{equ:update_moljo}. The full procedure is summarized in Algorithm \ref{alg:sample}.

\textbf{Hyperparameters.} Both $\Phi_V$ and $\Phi_P$ comprise 9 layers with a hidden dimension of 128, 16 attention heads, ReLU activation, and layer normalization. In constructing the protein–ligand graph, each atom is connected to its 32 nearest neighbors. For training, we follow MolCRAFT \citep{qu2024molcraft} and set the noise schedule as $\sigma_1=0.03$ for continuous variables and $\beta_1=1.5$ for discrete variables. The number of discrete steps used for training is $\hat{N}=1000$. For sampling, we perform $N=100$ steps. In each iteration, we sample $N_K=8$ candidates per training pocket and train $\Phi_V$ and $\Phi_P$ with 500K steps using the Adam optimizer \citep{kingma2014adam} with a learning rate of 0.005 and batch size of 8. Training the policy and value models takes around 7.5 days on a single NVIDIA A800 GPU. The sampling procedure for data enrichment takes $\sim$20 days on 4 NVIDIA A800 GPUs, and the postprocessing requires 6.5 days on a server with 32 CPU cores.

\section{Experiment details \label{app:exp_setup}}
\textbf{Baselines.} We adopt the following baselines for comparison with reference-size molecules:
\begin{itemize}[noitemsep,topsep=0pt,parsep=5pt,partopsep=0pt,leftmargin=15pt]
    \item \textbf{Pocket2Mol} \citep{peng2022pocket2mol} employs an E(3)-equivariant network that iteratively selects a frontier atom and predicts its relative 3D position, element type, and bonding to existing atoms. 
    \item \textbf{MolCRAFT} \citep{qu2024molcraft} adopts Bayesian flow networks with a noise reduction strategy to perform multi-modal generation of atom coordinates and types.
    \item \textbf{AliDiff} \citep{gu2024aligning} performs exact energy preference optimization (E$^2$PO), a regularized variant of direct preference optimization, to shift the sampling distribution of diffusion models toward low-energy, high-affinity states.
    \item \textbf{MolJO} \citep{qiu2025empower} introduces joint gradient guidance on both continuous and discrete variables within the BFN framework. 
    \item \citet{lee2025enhancing} explores multi-reward optimization by applying E$^2$PO to Bayesian flow networks.
    \item \textbf{DiffGui} \citep{hu2025target} incorporates the existence of a certain property $c\in \{0,1,\emptyset\}$ to guide the sampling process of diffusion models.
    \item \textbf{PAFlow} \citep{zhou2026prior} also performs gradient guidance on flow-matching models to improve binding affinity and proposes a learnable atom count predictor based on the pocket structure. 
    \item \textbf{SeFMol} \citep{zhang2026steering} leverages a standard PPO-KL algorithm \citep{schulman2017proximal} to perform reinforcement learning on a diffusion model, optimizing for chemical plausibility. It also combines a property guidance strategy to mitigate the reward sparsity issue.
    \item \textbf{DEPPA} \citep{xue2026fine} also adopts PPO to perform RL on diffusion models and leverages a critic-free advantage estimation similar to GRPO \citep{shao2024deepseekmath}. The reward objectives consist of binding affinity, drug-likeliness, synthetic accessibility, and diversity.

\end{itemize}

We additionally adopt the following baselines for comparison with a larger molecular size:
\begin{itemize}
[noitemsep,topsep=0pt,parsep=5pt,partopsep=0pt,leftmargin=15pt]
    \item \textbf{DecompDPO} \citep{cheng2024decomposed} fine-tunes DecompOpt \citep{zhou2024decompopt} by direct preference optimization using both molecular-level and fragment-level preference pairs and introduces physics-informed regularization to maintain conformational plausibility.
    \item \textbf{TacoGFN} \citep{shen2024target} proposes to generate molecules by packing building blocks in an autoregressive manner and leverages GFlowNet \citep{bengio2023gflownet} to perform online reinforcement learning. 
    \item \textbf{3DSynthFlow} \citep{shen2025compositional} extends TacoGFN by introducing a flow matching process to determine the 3D coordinates of each atom in the building block. 
\end{itemize}

\textbf{Additional evaluation metrics.} In addition to the evaluation metrics reported in the main document, we incorporate the following evaluation metrics:
\begin{itemize}[noitemsep,topsep=0pt,parsep=5pt,partopsep=0pt,leftmargin=15pt]
    \item \textbf{Completeness}, defined as the proportion of molecules consisting of a single connecting component.
    \item \textbf{Strain Energy} \citep{harris2023benchmarking}, which quantifies the internal energy of the generation. A lower energy indicates that the pose is more stable.
    \item \textbf{PoseBusters Validity} \citep{buttenschoen2024posebusters}, defined as the proportion of molecules that pass all 20 validity tests proposed by PoseBuster.
\end{itemize}

\section{Additional experiments and analysis \label{app:results}}
\subsection{Analysis on gradient guidance and gradient-free guidance \label{app:mix_guide}}
\begin{figure}[!tp]
    \centering
    \includegraphics[width=0.78\linewidth]{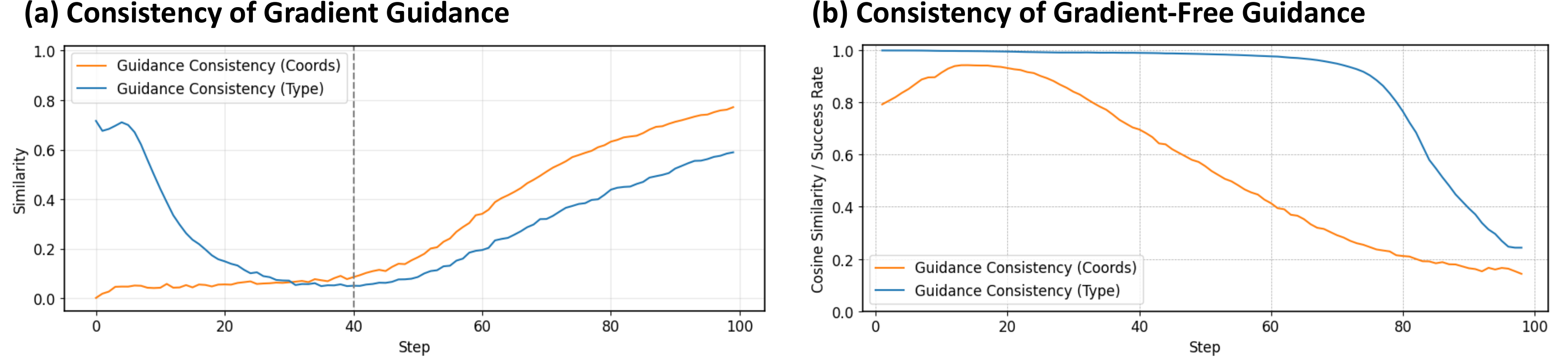}

    \caption{Analysis of guidance consistency for gradient guidance and gradient-free guidance.}
    \label{fig:consistency}
\end{figure}

\textbf{Gradient guidance.} In \rev{Fig.~\ref{fig:guidance_analysis}}(a), we investigate the reliability of soft value estimation across different sampling steps. We first select 5 protein pockets and generate 64 sampling trajectories for each pocket using gradient guidance. For the $i$-th ($i=10, 20, \cdots, 90$) step of each trajectory, we start from the current posterior belief $\theta_i$ and use the reference model to generate 64 molecules. We calculate the rewards of the molecules and report the average Pearson correlation between the average reward (64-pass Monte Carlo estimation) and the reward of a randomly selected molecule (1-pass Monte Carlo estimation) for the 320 trajectories. We also evaluate the effect of gradient guidance by removing it during the first $k$ steps ($k=10,20,\cdots,90$) and reporting the resulting success rate of generated molecules. In addition, we evaluate guidance consistency measured by the cosine similarity of gradients between consecutive steps in Fig. \ref{fig:consistency}(a):
\begin{equation}
C_\text{GG}^{(i)}=\left[\text{CosSim}\left(\mathbf{g}_\mu^{(i)},\mathbf{g}_\mu^{(i+1)}\right),\text{CosSim}\left(\mathbf{g}_\mathbf{v}^{(i)},\mathbf{g}_\mathbf{v}^{(i+1)}\right)\right]
\end{equation}
where $\mathbf{g}_\mu^{(i)}, \mathbf{g}_\mathbf{v}^{(i)}$ are the gradients on continuous and discrete variables.

As shown in the figure, the correlation between 1-pass and 64-pass MC estimates of the soft value function is near zero during the first 40 sampling steps, rises sharply between steps 40 to 70, and subsequently stabilizes around 1. As illustrated in Fig. \ref{fig:vis_traj}, the BFN model first explores suitable binding modes in early generation steps, then refines the molecular structure in intermediate steps, and finally performs minor adjustments in the last steps. Therefore, estimating the value of early states is intractable due to the high noise in the inputs. As a result, removing gradient guidance has a negligible impact in the first 40 steps, but leads to significant performance drops in later steps. 

Interestingly, the consistency of gradients for continuous coordinates increases along the sampling trajectory, whereas for discrete atom types it decreases during the first 40\% of generation before rising again. We attribute this behavior to the early-stage shift of categorical probabilities toward the chemical prior, which encourages the selection of common atom types such as carbon, nitrogen, and oxygen.

\textbf{Gradient-free guidance.} In \rev{Fig.~\ref{fig:guidance_analysis}}(b), we explore the effect of gradient-free guidance in different sampling steps. Specifically, we calculate the cosine similarity between the predictions of the reward-conditioned policy model $\Phi_P$ and the reference model $\Phi_{\text{ref}}$. Besides, we perform experiments in which $\Phi_{\text{ref}}$ is applied exclusively in the last $N-k$ steps ($k=10,20,\cdots,90$) and report the resulting success rate of the generated molecules. To further assess guidance consistency, we compute the cosine similarity of the guidance vectors between consecutive steps in Fig. \ref{fig:consistency}(b):
\begin{equation}
\begin{aligned}
        &d^\mathbf{x}_i=\Phi_P(\mathbf{s}_i|R;t_i)^\mathbf{x}-\Phi_{\text{ref}}(\mathbf{s}_i)^\mathbf{x},\quad d^\mathbf{v}_i=\Phi_P(\mathbf{s}_i|R;t_i)^\mathbf{v}-\Phi_{\text{ref}}(\mathbf{s}_i)^\mathbf{v}\\
    &C_{\text{GFG}}^{(i)}=\left[\text{CosSim}\left(d^\mathbf{x}_i,d^\mathbf{x}_{i+1}\right),\text{CosSim}\left(d^\mathbf{v}_i,d^\mathbf{v}_{i+1}\right)\right].
\end{aligned}
\end{equation}
As shown in the figure, the predictions of $\Phi_P$ and $\Phi_{\text{ref}}$ converge as the generative process progresses, reflecting increased confidence in the parameter beliefs. However, the minor adjustments made in the late sampling steps are often inconsistent and fail to effectively exploit these states. Consequently, replacing $\Phi_P$ with $\Phi_{\text{ref}}$ during the final 60\% steps has little impact on sampling performance, highlighting the limited utility of gradient-free guidance in late-stage generation. These findings motivate the development of our mixed guidance strategy.

\subsection{Additional results \label{app:main_results}}
We report the strain energy and completeness for RL4SBDD-M and other baselines in Tab. \ref{tab:strain_comp}. RL4SBDD-M achieves the lowest median strain energy, indicating that the generated poses are conformationally stable. Moreover, RL4SBDD-M achieves a completeness of 95.2\%, which is comparable to state-of-the-art models. Notably, enhancing binding affinity while preserving molecular connectivity remains a fundamental challenge, as over-optimization can lead to disconnected fragments that strongly bind to different regions of the pocket.

\begin{figure}[!tp]
    \centering
    \includegraphics[width=0.78\linewidth]{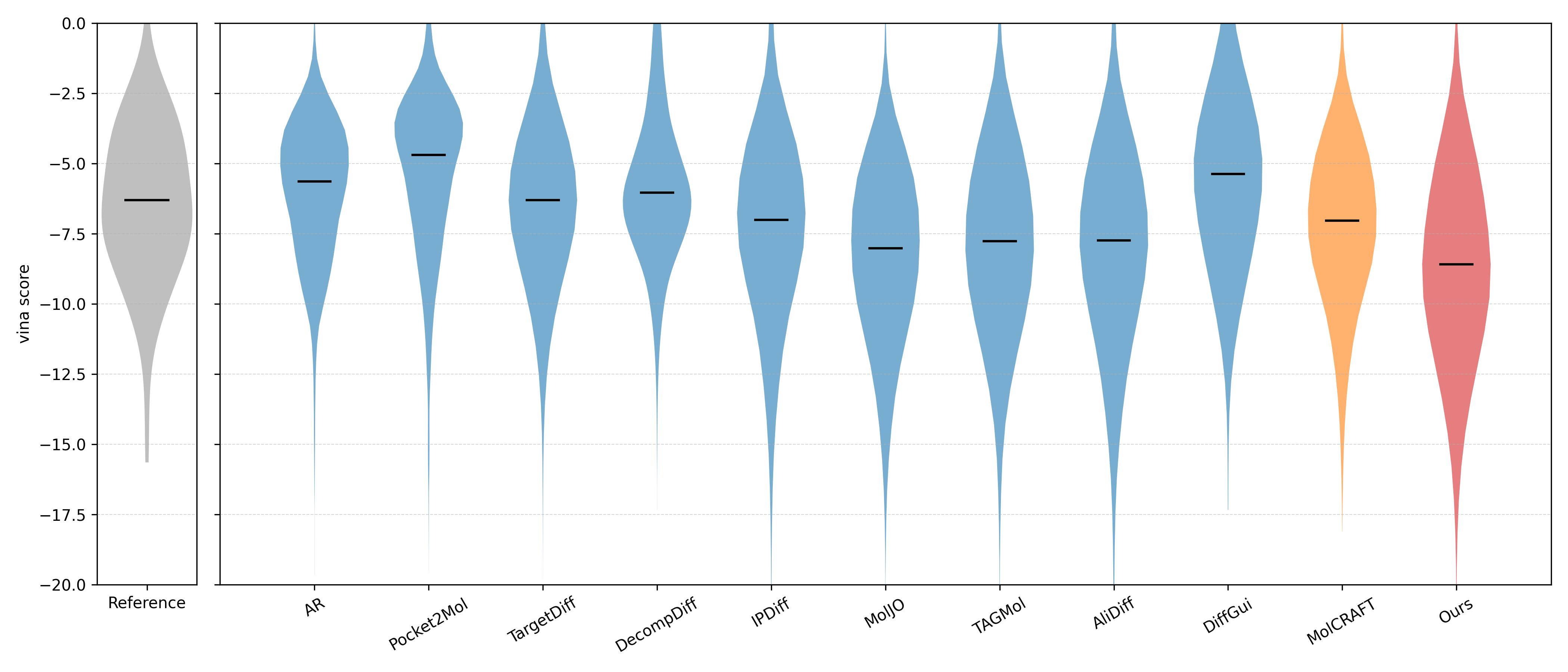}

    \caption{Violin plot of Vina Score for RL4SBDD-M and other baselines.}
    \label{fig:score}
    \vspace{-3pt}
\end{figure}

\begin{figure}[!tp]
    \centering
    \includegraphics[width=0.78\linewidth]{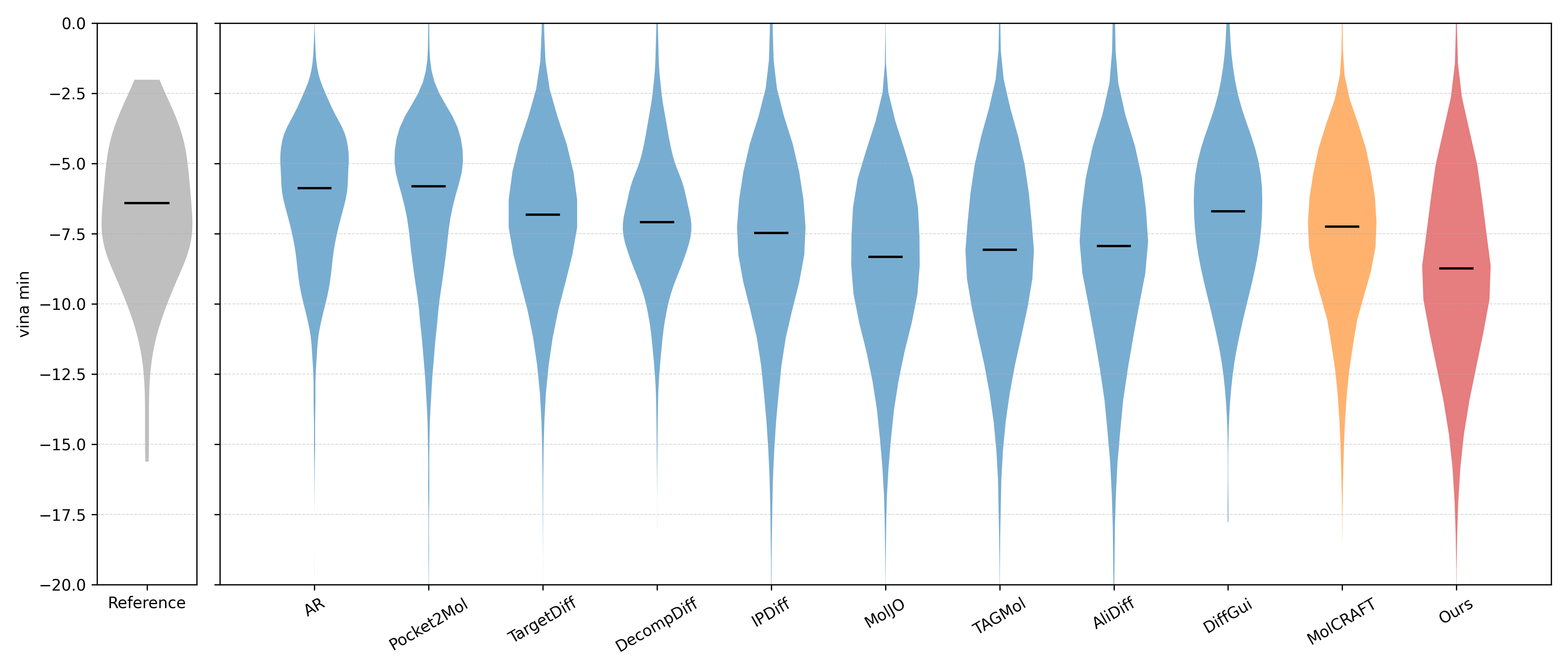}

    \caption{Violin plot of Vina Min for RL4SBDD-M and other baselines.}
    \label{fig:min}
    \vspace{-3pt}
\end{figure}

\begin{figure}[!tp]
    \centering
    \includegraphics[width=0.78\linewidth]{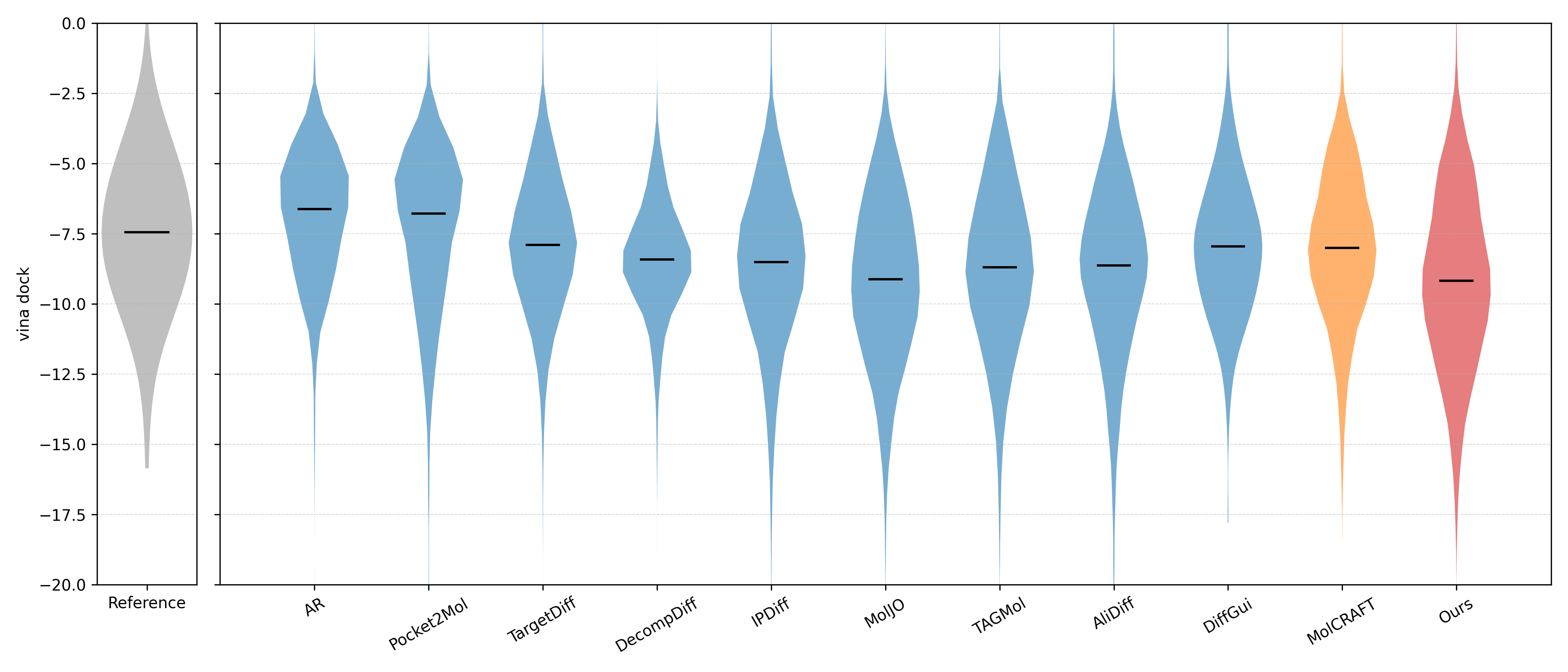}

    \caption{Violin plot of Vina Dock for RL4SBDD-M and other baselines.}
    \label{fig:dock}
    \vspace{-3pt}
\end{figure}

\begin{figure}[!tp]
    \centering
    \includegraphics[width=0.78\linewidth]{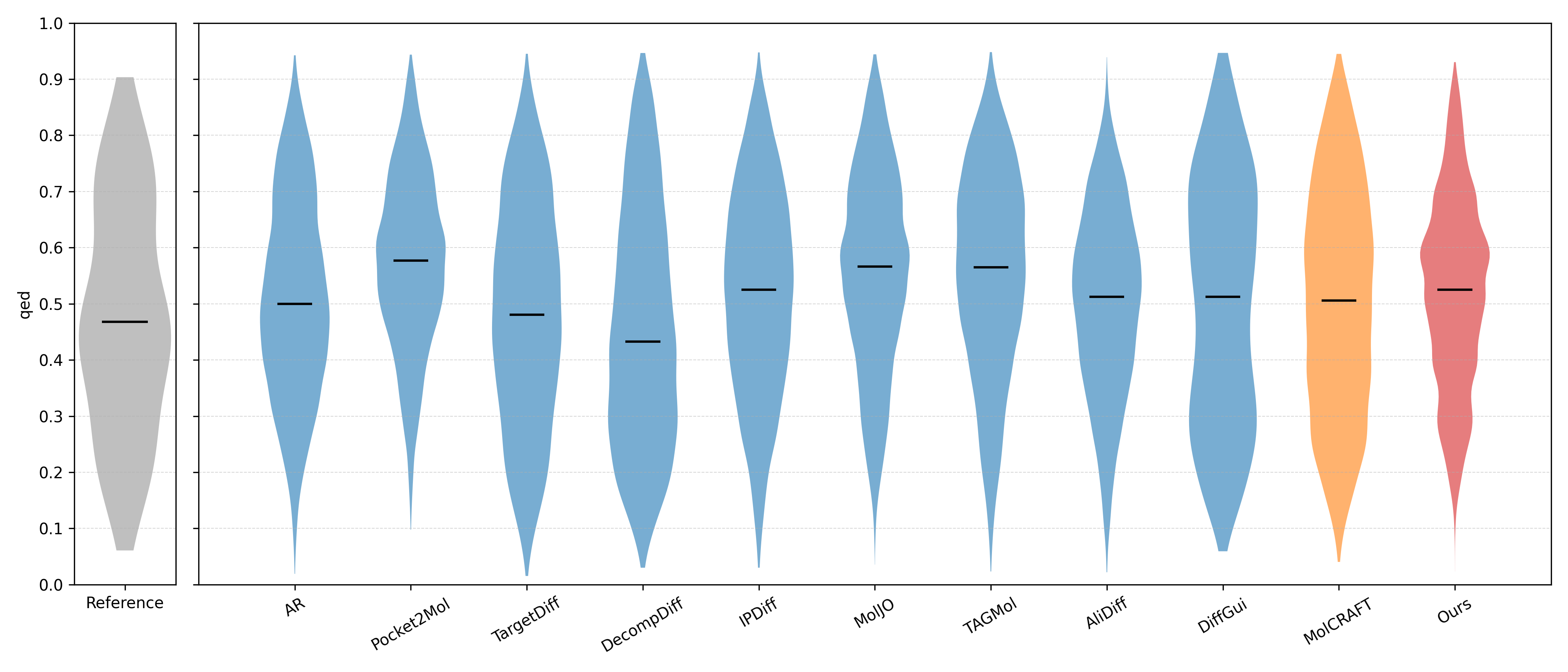}

    \caption{Violin plot of QED for RL4SBDD-M and other baselines.}
    \label{fig:qed}
    \vspace{-3pt}
\end{figure}

\begin{figure}[!tp]
    \centering
    \includegraphics[width=0.78\linewidth]{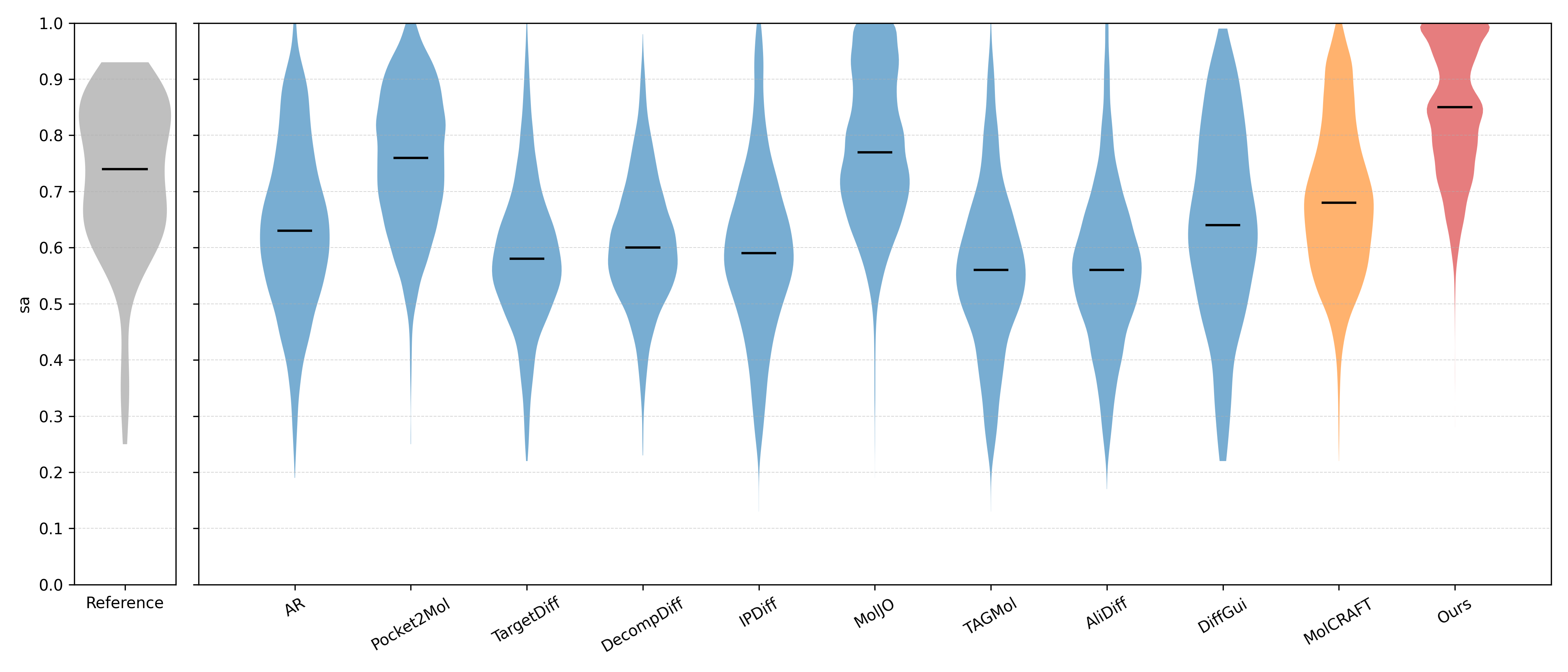}

    \caption{Violin plot of SA for RL4SBDD-M and other baselines.}
    \label{fig:sa}
    \vspace{-3pt}
\end{figure}

Besides, we visualize the distributions of Vina Score, Vina Min, Vina Dock, QED, and SA for RL4SBDD-M and other baselines in Figs.~\ref{fig:score}--\ref{fig:sa}. Across all metrics, our model demonstrates consistent improvements over the reference model, underscoring its ability to balance binding quality with drug-likeness.

\begin{table}[!tp]
\centering
\small
\caption{Paired significance tests between MolJO and RL4SBDD on test pockets.}
\label{tab:significance}
\setlength{\tabcolsep}{2.5pt}
\begin{tabular}{lccccc}
\toprule
\textbf{Model} & \textbf{Vina Score ($\downarrow$)} & \textbf{Vina Min ($\downarrow$)} & \textbf{Vina Dock ($\downarrow$)} & \textbf{QED ($\uparrow$)} & \textbf{SA ($\uparrow$)} \\
\midrule
MolJO & -7.52 & -8.33 & -9.05 & 0.56 & 0.78 \\
\midrule
\multirow{2}{*}{RL4SBDD-M ($r_1$)} & \textbf{-8.94} & \textbf{-9.44} & \textbf{-9.88} & 0.51 & 0.70 \\
& ($p$=1.1e-11) & ($p$=1.1e-12) & ($p$=2.3e-8) & ($p$=9.7e-7) & ($p$=8.4e-16) \\
\midrule
\multirow{2}{*}{RL4SBDD-M ($r_2$)} & -7.97 & -8.67 & -9.20 & 0.54 & \textbf{0.85} \\
& ($p$=2.0e-12) & ($p$=1.4e-11) & ($p$=4.9e-2) & ($p$=5.9e-4) & ($p$=2.7e-32) \\
\midrule
\multirow{2}{*}{RL4SBDD-M ($r_3$)} & -7.82 & -8.52 & -8.89 & \textbf{0.67} & 0.80 \\
& ($p$=3.4e-7) & ($p$=2.1e-5) & ($p$=1.3e-1) & ($p$=3.3e-27) & ($p$=7.8e-5) \\
\bottomrule
\end{tabular}
\end{table}

\begin{table}[!tp]
\centering
\small

\caption{Performance comparison with a larger molecular size. ($\uparrow$)/($\downarrow$) indicates the higher/lower the better. SR is short for success rate. Avg. and Med. are short for average and median. The best and second best results are marked \textbf{bold} and \underline{underlined}.\label{tab:large_results}}
\setlength{\tabcolsep}{2.5pt} %
\begin{tabular}{lccccccc}
\toprule
\multirow{2}{*}{Methods} 
& \multicolumn{2}{c|}{Vina Dock ($\downarrow$)} 
& QED ($\uparrow$) 
& SA ($\uparrow$) 
& Div ($\uparrow$) 
& SR ($\uparrow$)
& Size \\
 & Avg. & Med. & Avg. & Avg. & Avg. & Avg. & Avg. \\
\midrule
Reference & -7.45 & -7.26 & 0.48 & 0.73 & - & 25.0\% & 22.4 \\
\midrule
DecompDiff & -8.39 & -8.43 & 0.45 & 0.61 & \textbf{0.68} & 24.5\% & 29.4 \\
MolCRAFT & -9.25 & -9.20 & 0.46 & 0.62 & \underline{0.61} & 36.1\% & 29.4 \\
DecompOpt & -8.98 & -9.01 & 0.48 & 0.65 & 0.60 & 52.5\% & 32.9 \\
MolJO & -10.53 & -10.48 & 0.50 & 0.72 & 0.57 & \underline{64.2\%} & 30.0 \\
DecompDPO  & -9.90 & -10.08 & 0.48 & 0.60 & \underline{0.61} & 52.1\% & 32.9 \\
TacoGFN & -9.20 & -9.28 & \underline{0.67} & \underline{0.79} & 0.53 & 56.0\% & 30.5 \\ 
3DSynthFlow (high $\beta$) & -9.42 & -9.61 & \textbf{0.73} & - & - & - & - \\
\midrule
RL4SBDD-M (Ours, $r_1$) & \textbf{-11.52} & \textbf{-11.50} & 0.45 & 0.66 & 0.49 & 49.2\% & 29.2 \\
RL4SBDD-M (Ours, $r_2$) & \underline{-10.53} & \underline{-10.69} & 0.44 & \textbf{0.80} & 0.49 & \textbf{66.5\%} & 29.8 \\
RL4SBDD-M (Ours, $r_3$) & -10.03 & -10.14 & 0.63 & 0.75 & 0.51 & 61.6\% & 29.6 \\
\bottomrule
\end{tabular}
\end{table}

\begin{table}[!tp]
\small
\centering

\caption{Performance comparison between RL4SBDD-M and baseline models for median strain energy, completeness, and PoseBusters validity. (\ensuremath{\uparrow})/(\ensuremath{\downarrow}) indicates the higher/lower the better. The best results are marked \textbf{bold}.}
\label{tab:strain_comp}
\begin{tabular}{lccc}
\toprule
Model & Med. Strain Energy ($\downarrow$) & Complete ($\uparrow$) & PB-Valid ($\uparrow$) \\
\midrule
Reference & 114 & 100\% & 95\% \\
\midrule
AR & 608 & 93.5\% & 95.0\%\\
Pocket2Mol & 186 & 96.3\% & 59.0\% \\
TargetDiff & 1208 & 90.4\% & 50.5\% \\
DecompDiff & 983 & 72.0\% & 71.7\% \\
MolCRAFT & 196 & 96.7\% & 84.6\% \\
RGA & - & 52.2\% & - \\
DecompOpt & 861 & 2.6\% & 48.0\% \\
MolJO & 163 & \underline{97.3\%} & \textbf{87.1\%} \\
\midrule 
RL4SBDD-M (Ours, $r_1$) & 197 & \textbf{97.8\%} & 82.8\% \\
RL4SBDD-M (Ours, $r_1$) & \underline{125} & 95.2\% & \underline{85.1\%} \\
RL4SBDD-M (Ours, $r_2$) & \textbf{111} & 93.4\% & 83.5\% \\
\bottomrule
\end{tabular}
\end{table}

\subsection{Structure-based molecule optimization \label{app:sbmo}}
\textbf{Task definition.} Recently, structure-based molecule optimization (SBMO) \citep{zhou2024decompopt, qiu2025empower} has emerged as a more challenging extension of SBDD. Unlike de novo generation, SBMO focuses on modifying the reference molecule within the protein pocket to satisfy various alignment objectives. This task holds significant potential for real-world drug discovery, as it enables the design of \textit{“me-better”} drugs. Following MolJO \citep{qiu2025empower}, we adopt three experiment settings for SBMO, described below:

\begin{itemize}[noitemsep,topsep=0pt,parsep=5pt,partopsep=0pt,leftmargin=15pt]
\item \textbf{R-group Optimization} This setting mimics the lead optimization process in drug discovery, where the Bemis-Murcko scaffold \citep{bemis1996properties} of the reference molecule is fixed to preserve the binding mode, and the R-groups on side chains are substituted to improve binding affinity and drug-likeness. We follow MolJO \citep{qiu2025empower} and constrain the number of atoms to match that of the reference molecule.

\item \textbf{Fragment Growing} This setting seeks to enlarge the molecule and enhance the desired properties. Similar to R-group optimization, the Bemis–Murcko scaffold of the reference molecule is fixed, but the model is allowed to generate additional atoms beyond the reference structure.

\item \textbf{Scaffold Hopping} This setting reflects a widely used pharmaceutical strategy that maintains functional groups crucial for binding while redesigning the molecular scaffold to connect these groups and overcome limitations of the original structure. In our experiments, we fix the atoms outside the Bemis-Murcko scaffold of the reference molecule and require the model to generate new scaffold atoms.
\end{itemize}

\textbf{Implementation details.} We perform experiments on the test set of CrossDocked2020, extract the Bemis-Murcko scaffold of reference molecules using RDKit \citep{landrum2013rdkit}, and sample 10 molecules per pocket for evaluation. For R-group optimization and fragment growing, we mask scaffold atoms in the reference molecule, while for fragment growing, we additionally introduce unmasked atoms to allow expansion. For scaffold hopping, we instead mask non-scaffold atoms. Sampling is performed directly without additional fine-tuning. At each sampling step, predicted coordinates and atom types for masked atoms are replaced with their original values from the reference molecule.

\textbf{Hyperparameters.} In SBMO experiments, we use $r_2$ as the reward, set $1/\lambda = 30, \rev{w = 0}$ for the R-group optimization and fragment growing, and $1/\lambda = 15, \rev{w = 0}$ for scaffold hopping, as larger guidance weights are found to produce incomplete molecules. Other hyperparameters follow the SBDD settings. 

\textbf{Results and analysis.} Tab. \ref{tab:sbdd_results} compares RL4SBDD-M with baseline methods across different SBMO settings. Our model consistently achieves the best performance, improving the state-of-the-art method MolJO by 3.5\%, 1.6\%, and 4.2\% absolute gains in success rate for R-group design, fragment growing, and scaffold hopping, respectively. We notice reduced connectivity of the generated molecules, especially for scaffold hopping. We attribute this to over-optimization, \textit{i.e.}, our model tends to propose overly aggressive binding modes that cannot be realized given the limited number of available free atoms.  

\begin{table}[!tp]
\centering

\caption{Performance comparison of RL4SBDD-M and baselines for structure-based molecule optimization. \textit{Redesign} is short for R-group optimization, \textit{Growing} is short for fragment growing, and \textit{Hopping} is short for scaffold hopping. (\ensuremath{\uparrow})/(\ensuremath{\downarrow}) indicates the higher/lower the better. The best results are marked \textbf{bold}.}
\label{tab:sbdd_results}
\resizebox{\textwidth}{!}{%
\begin{tabular}{llcccccccccc}
\toprule
\multirow{2}{*}{Task} & \multirow{2}{*}{Methods} 
& \multicolumn{2}{c}{Vina Score (\ensuremath{\downarrow})} 
& \multicolumn{2}{c}{Vina Min (\ensuremath{\downarrow})} 
& \multicolumn{2}{c|}{Vina Dock (\ensuremath{\downarrow})} 
& QED (\ensuremath{\uparrow}) & SA (\ensuremath{\uparrow}) & Complete (\ensuremath{\uparrow}) & SR (\ensuremath{\uparrow}) \\
 & & Avg. & Med. & Avg. & Med. & Avg. & Med. & Avg. & Avg. & Avg. & \% \\
\midrule
 - & Reference & -6.36 & -6.46 & -6.71 & -6.49 & -7.45 & -7.26 & 0.48 & 0.73 & 100\% & 25.0\% \\
\midrule
\multirow{5}{*}{Redesign} 
 & TargetDiff & -6.14 & -6.21 & -6.79 & -6.58 & -7.70 & -7.61 & 0.50 & 0.64 & 85.5\% & 18.9\% \\
 & TAGMol     & -6.60 & -6.66 & -7.10 & -6.80 & -7.63 & -7.76 & 0.53 & 0.62 & 87.0\% & 19.2\% \\
 & MolCRAFT   & -6.63 & -6.70 & -7.12 & -6.91 & -7.79 & -7.72 & 0.49 & 0.67 & \textbf{96.7\%} & 22.7\% \\
 & MolJO      & -7.13 & -7.28 & -7.62 & -7.39 & -8.16 & \textbf{-8.20} & 0.57 & 0.68 & 95.1\% & 29.0\% \\
 & RL4SBDD-M(Ours) & \textbf{-7.22} & \textbf{-7.37} & \textbf{-7.64} & \textbf{-7.58} & \textbf{-8.30} & -8.19 & \textbf{0.60} &  \textbf{0.69} & 90.0\%  &  \textbf{32.5\%} \\
\midrule

\multirow{5}{*}{Growing} 
 & TargetDiff & -6.73 & -7.29 & -7.60 & -7.67 & -8.89 & -8.79 & 0.39 & 0.52 & 71.6\% & 11.2\% \\
 & TAGMol     & -7.30 & -7.70 & -8.08 & -7.81 & -8.92 & -8.78 & 0.47 & 0.53 & 78.7\% & 11.8\% \\
 & MolCRAFT   & -6.96 & -7.47 & -7.86 & -7.73 & -8.80 & -8.65 & 0.44 & 0.59 & 91.7\% & 19.9\% \\
 & MolJO      & -8.08 & -8.35 & -8.79 & -8.58 & -9.21 & -9.45 & 0.53 & 0.62 & \textbf{93.2\%} & 32.7\%  \\
  & RL4SBDD-M(Ours) & \textbf{-8.70} & \textbf{-8.85} & \textbf{-9.12} & \textbf{-9.01} & \textbf{-9.63} & \textbf{-9.49} & \textbf{0.56} &  \textbf{0.64} & 88.5\%  &  \textbf{34.3\%} \\
\midrule

\multirow{5}{*}{Hopping} 
 & TargetDiff & -5.72 & -5.78 & -6.00 & -5.83 & -6.31 & -6.66 & 0.39 & 0.65 & 63.3\% & 6.2\% \\
 & TAGMol     & -6.17 & -6.10 & -6.46 & -6.07 & -7.19 & -6.80 & 0.44 & 0.62 & 68.7\% & 6.9\% \\
 & MolCRAFT   & -6.31 & -6.17 & -6.58 & -6.40 & -7.25 & -7.15 & 0.42 & 0.67 & 89.9\% & 14.6\% \\
 & MolJO      & -6.86 & -6.50 & -7.13 & -6.70 & -7.67 & -7.58 & 0.46 & 0.68 & \textbf{90.5\%} & 23.6\% \\
 & RL4SBDD-M(Ours) & \textbf{-7.03} & \textbf{-6.95} & \textbf{-7.19} & \textbf{-7.01} & \textbf{-7.79} & \textbf{-7.85} &  \textbf{0.49} & \textbf{0.71} & 77.4\% & \textbf{27.8\%}  \\
\bottomrule
\end{tabular}
}
\end{table}
\subsection{Multi-objective controllability and trade-offs \label{app:trade_off}}
A critical challenge in molecule generation is balancing competing objectives, such as binding affinity and molecular potency. We evaluate the model’s ability to navigate this trade-off through two distinct mechanisms detailed below.

\begin{table}[!tp]
\centering
\caption{Performance metrics (Med. Vina Score / Avg. SA) for varying gradient weights.}
\label{tab:weight_grad}
\begin{tabular}{lccc}
\toprule
 & $w_{\text{affinity}}=1$ & $w_{\text{affinity}}=0.5$ & $w_{\text{affinity}}=0$ \\
\midrule
$w_{\text{SA}}=1$   & -8.18 / 0.76 & -7.74 / 0.77 & -6.94 / 0.80 \\
$w_{\text{SA}}=0.5$ & -8.91 / 0.74 & -7.94 / 0.76 & -7.02 / 0.79 \\
$w_{\text{SA}}=0$   & -9.01 / 0.69 & -8.34 / 0.71 & -6.95 / 0.67 \\
\bottomrule
\end{tabular}
\end{table}

\begin{table}[!tp]
\centering
\caption{Performance metrics (Med. Vina Score / Avg. SA) for varying conditioning labels.}
\label{tab:cond_label}
\begin{tabular}{lccc}
\toprule
 & $c_{\text{affinity}}=1$ & $c_{\text{affinity}}=0.5$ & $c_{\text{affinity}}=0$ \\
\midrule
$c_{\text{SA}}=1$   & -8.38 / 0.83 & -7.59 / 0.84 & -6.31 / 0.83 \\
$c_{\text{SA}}=0.5$ & -8.21 / 0.71 & -7.51 / 0.68 & -6.30 / 0.67 \\
$c_{\text{SA}}=0$   & -8.03 / 0.65 & -7.47 / 0.62 & -6.06 / 0.58 \\
\bottomrule
\end{tabular}
\end{table}

\paragraph{Weighted gradient with $\Phi_V$.} Instead of using identical weights to combine the gradients of different reward components, we apply independent weights for each component and investigate the impacts on model performance. Specifically, we conduct experiments with $r_2$ with different combinations of $w_{\text{affinity}}$ for Affinity and $w_{\text{SA}}$ for SA. As shown in Tab. \ref{tab:weight_grad}, prioritizing either affinity or SA leads to significant gains in the desired objective at the expense of the other, indicating a pronounced trade-off.

\paragraph{Steering conditioning labels with $\Phi_P$.} Instead of using the maximum score 1 as the conditioning label for all the reward components, we study the impact of adjusting the condition labels $c_{\text{affinity}}$ and $c_{\text{SA}}$ for $r_2$ and report the results in Tab \ref{tab:cond_label}. When we fix $c_{\text{SA}}=1$, shifting $c_{\text{affinity}}$ from 0 to 1 leads to a significant improvement of Vina Score from -6.31 to -8.38 while maintaining the SA scores, suggesting that the conditioning design allows the model to regulate one objective while preserving the other. Interestingly, when $c_{\text{SA}}=0$, shifting $c_{\text{affinity}}$ from 0 to 1 leads to a slight increase in SA scores, which indicates a slightly positive correlation between the two objectives. Nevertheless, it is non-trivial to achieve both high affinity and synthesizability simultaneously.

\subsection{More ablation studies \label{app:ablation}}
\begin{figure}[!tp]
    \centering
    \begin{minipage}{0.6\textwidth}
    \includegraphics[width=\linewidth]{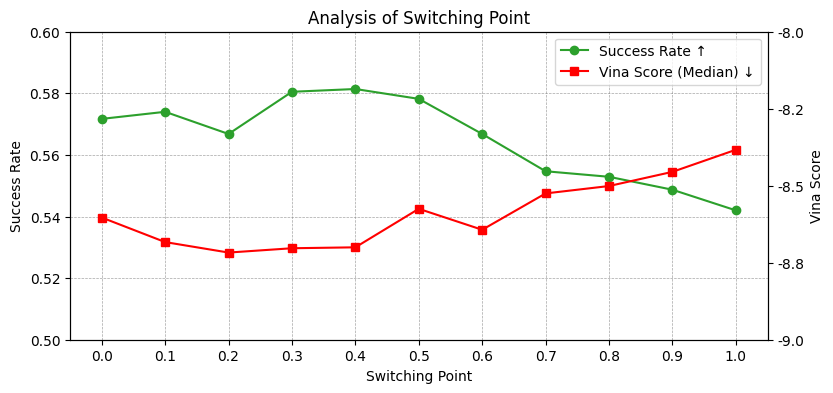}

    \caption{The success rate and Vina Score of different switching points $\tau$.}
    \label{fig:switch}
    \end{minipage}
    \begin{minipage}{0.35\textwidth}
    \includegraphics[width=\linewidth]{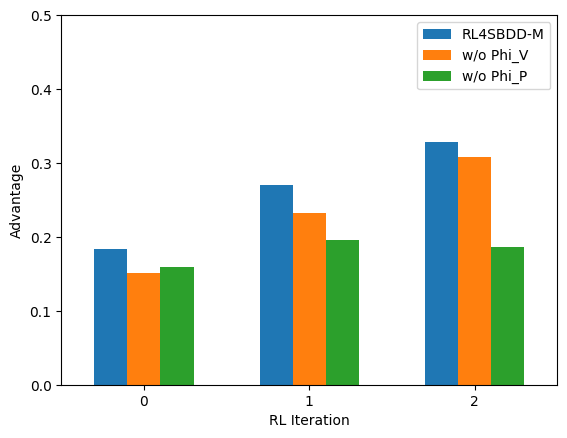}

    \caption{Reward improvement over the reference policy across RL iterations.}
    \label{fig:rl_iters}
    \end{minipage}
\end{figure}
\textbf{Impacts of switching point.} We investigate different choices of switching point $\tau$ with $r_2$, as shown in Fig. \ref{fig:switch}. The results indicate that the optimal choice lies between 0.3 and 0.4, which corroborates our prior findings that gradient-free guidance brings more improvements in the early stages of generation, while gradient guidance mostly benefits in later stages. Besides, using a smaller $\tau$ results in only a minor performance degradation, suggesting that the conditional policy model alone is capable of providing near-optimal actions even without gradient-free guidance.  

\textbf{Impacts of guidance weight.} We study the effects of guidance weights, $1/\lambda$ in gradient guidance and $w$ in gradient-free guidance with $r_2$. A large $1/\lambda$ or $w$ indicates that the sampling policy is more focused on reward maximization, while smaller values encourage stronger adherence to the reference model. To reduce computational cost, we sample 10 molecules for each pocket in the test set and report the metrics. \rev{At $1/\lambda=30$, the highest success rate among the tested values of $w$ is 58.1\% at $w=0.2$ (Table~\ref{tab:hparams}). At $w=5.0$, success falls to 51.5\% and completeness to 72.7\%. The main SBDD experiments use $1/\lambda=30$ and $w=0.2$. The configuration field \texttt{cfg\_guide\_weight} stores $1+w$, so its corresponding value is $1.2$.}

\begin{table}[!tp]
\centering
\footnotesize

\caption{Analysis on different guidance scales. (\ensuremath{\uparrow})/(\ensuremath{\downarrow}) indicates the higher/lower the better. SR is short for success rate. Avg. and Med. are short for average and median. The best results are marked \textbf{bold}.}
\setlength{\tabcolsep}{3pt} %
\begin{tabular}{cccccccccc}
\toprule
\multirow{2}{*}{$1/\lambda$} 
& \multirow{2}{*}{$w$}
& \multicolumn{2}{c}{Vina Score ($\downarrow$)} 
& \multicolumn{2}{c}{Vina Min ($\downarrow$)} 
& QED ($\uparrow$) 
& SA ($\uparrow$) 
& Complete ($\uparrow$)
& SR ($\uparrow$) \\
& & Avg. & Med. & Avg. & Med. & Avg. & Avg. & Avg. & Avg. \\
\midrule
1 & 0.2 & -7.66 & -8.21 & -8.32 & -8.38 & 0.54 & 0.86 & \textbf{96.2\%} & 53.2\% \\
5 & 0.2 & -7.47 & -8.36 & -8.25 & -8.51 & \textbf{0.55} & 0.86 & 96.1\% & 53.5\% \\
10 & 0.2 & -7.61 & -8.43 & -8.48 & -8.57 & 0.54 & 0.86 & 95.1\% & 56.4\% \\
20 & 0.2 & \textbf{-8.18} & -8.63 & -8.66 & \textbf{-8.90} & 0.53 & 0.84 & 94.7\% & 58.0\% \\
30 & 0.2 & -7.97 & \textbf{-8.70} & \textbf{-8.67} & -8.87 & 0.54 & \textbf{0.85} & 95.2\% & \textbf{58.1\%} \\
50 & 0.2 & -6.42 & -8.28 & -7.72 & -8.40 & 0.50 & 0.77 & 52.9\% & 48.1\% \\
\midrule
30 & 0.0 & -7.78 & -8.60 & -8.59 & -8.80 & 0.52 & \textbf{0.85} & \textbf{95.3\%} & 57.2\% \\
30 & 0.2 & \textbf{-7.97} & \textbf{-8.70} & \textbf{-8.67} & \textbf{-8.87} & \textbf{0.54} & \textbf{0.85} & 95.2\% & \textbf{58.1\%} \\
30 & 0.5 & -7.21 & -8.73 & -8.51 & -8.90 & 0.53 & 0.83 & 88.6\% & 55.9\% \\
30 & 1.0 & -7.43 & -8.49 & -8.37 & -8.69 & 0.52 & 0.84 & 86.0\% & 55.1\% \\
30 & 5.0 & -6.54 & -7.97 & -8.00 & -8.25 & 0.51 & 0.84 & 72.7\% & 51.5\% \\
\bottomrule
\end{tabular}
\label{tab:hparams}
\end{table}

\begin{figure}[!tp]
    \centering
    \includegraphics[width=0.78\linewidth]{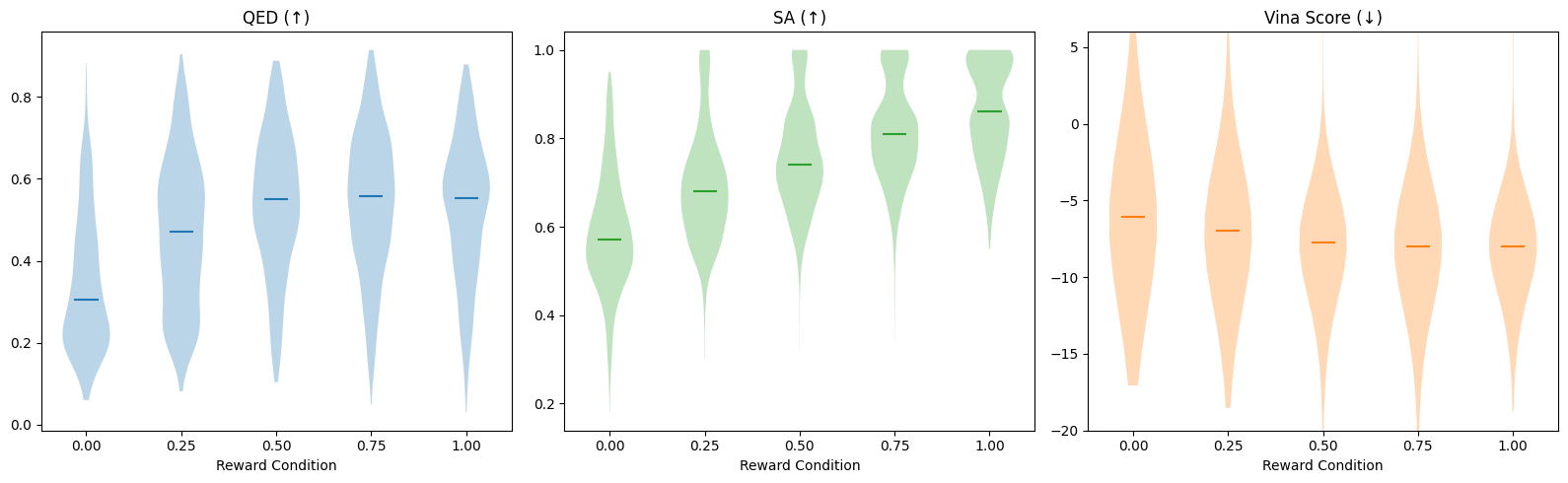}
    \caption{Violin plot of QED, SA, and Vina Score for the policy model with different reward conditions.}
    \label{fig:condition}
    \vspace{-3pt}
\end{figure}

\textbf{Impacts of conditioning label.} While the policy model $\Phi_P$ is primarily used to generate high-reward molecules conditioned on a sufficiently large $R$ during sampling, we investigate if the model could produce molecules whose reward scores align with different reward labels. Since normalized reward scores lie within [0, 1], we experiment with labels $\{$0, 0.25, 0.5, 0.75, 1$\}$ and visualize the distribution of QED, SA, and Vina Score of $\Phi_P$'s generations after the second round of iterative RL. As illustrated in Fig. \ref{fig:condition}, all metrics improve consistently as the conditioning label increases up to 0.75, although a gap remains between the desired reward and the achieved average scores. Interestingly, when the conditioning label is set to $1$, SA continues to improve beyond the $0.75$ setting, whereas QED and Vina Score slightly degrade. We attribute this to an out-of-distribution (OOD) effect, \textit{i.e.}, very few molecules achieve extremely high drug-likeness and binding affinity, making it difficult for the model to generalize reliably in this regime.

\subsection{Visualization of the sampling trajectory}

\begin{figure}[!tp]
\centering
\includegraphics[width=\linewidth]{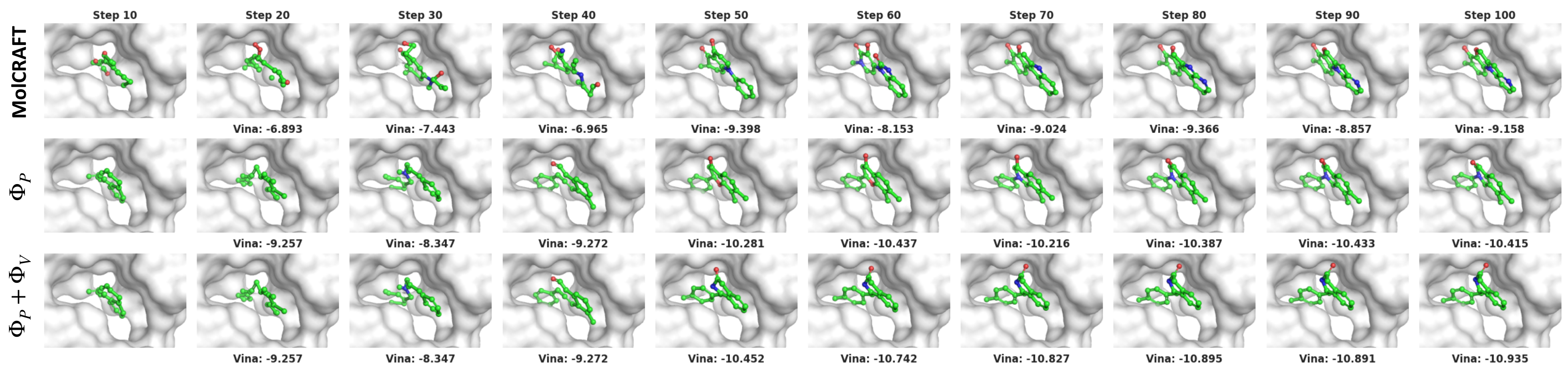}

\caption{\textbf{Visualization of the estimated molecules with the sampling trajectory} on protein 2V3R. We perform sampling with MolCRAFT, the conditional policy model $\Phi_P$, and RL4SBDD-M that incorporates gradient guidance in late generation steps.}
\label{fig:vis_traj}

\end{figure}

We visualize the sampling trajectory in Fig. \ref{fig:vis_traj} by showing the predicted molecules at different sampling steps. The first row depicts the sampling process of MolCRAFT \citep{qu2024molcraft} that constructs the molecule in a coarse-to-fine manner. The second row shows the trajectory of the reward-conditioned policy model, where the predicted pose shifts deeper into the pocket in the early sampling steps, resulting in tighter binding. In the third row, we follow the second-row trajectory for the first 40\% steps and apply gradient guidance in the remaining steps to assess its contribution. Notably, the oxygen atom attached to the pyridine ring is repositioned toward the upper-right region of the pocket, forming a stronger hydrogen bond and further improving affinity. These results validate the complementarity between $\Phi_P$, which defines a desirable global structure in early generation, and $\Phi_V$, which provides fine-grained refinements in later stages.

\subsection{\rev{Alignment with a TargetDiff backbone}}
\label{app:targetdiff}
\rev{We also applied RL4SBDD-M to TargetDiff \citep{guan20233d}, a diffusion backbone, using the affinity and synthetic accessibility reward $r_2$. On CrossDocked2020, the success rate increased from 12.1\% to 43.6\%, and the median Vina Score improved from $-6.30$ to $-7.99$ (Table~\ref{tab:targetdiff}).}

\begin{table}[!tp]
\color{RevisionBlue}\centering
\caption{CrossDocked2020 results for the TargetDiff backbone before and after alignment. QED and SA are means.}
\label{tab:targetdiff}
\begin{tabular}{lrrrr}
\toprule
Method & Med. Vina Score $\downarrow$ & QED $\uparrow$ & SA $\uparrow$ & SR $\uparrow$ \\
\midrule
TargetDiff & $-6.30$ & 0.50 & 0.60 & 12.1\% \\
RL4SBDD-M (TargetDiff, $r_2$) & $-7.99$ & 0.52 & 0.72 & 43.6\% \\
\bottomrule
\end{tabular}
\end{table}

\section{More related works}
\textbf{Search-based Models for Structure-based Drug Design} Recently, several research works propose to search for desirable molecules within the valid chemical space with evolutionary algorithms. Specifically, they start from the outputs of generative models, iteratively propose new candidates, and preserve the best molecules according to an oracle function. For example, RGA \citep{fu2022reinforced} defines cross-over and mutation operations based on chemical heuristics and develops an RL-based policy network to propose these operations. DecompOpt \citep{zhou2024decompopt} proposes new candidates by generating molecules conditioned on fragments favored by the oracle to enhance exploration efficiency. CIDD \citep{gao2025pushing} leverages large language models (LLMs) to suggest molecular modifications. EvoSBDD \citep{reidenbach2024evosbdd} directly optimizes the prior noise of generative models with black-box optimization to obtain improved molecular proposals. While these approaches have achieved promising results, they rely heavily on oracle feedback and lack direct preference alignment to generative models. In contrast, we show that a properly aligned model can benefit from oracle-based screening and outperform search-based methods with repeated sampling.

\textbf{Reinforcement learning for molecule design} Reinforcement learning (RL) has become a widely adopted paradigm for optimizing non-differentiable objectives in goal-directed molecular design. Most existing works treat valid molecules as states and structural modifications as actions, and generate molecules without explicitly considering the pocket structure. Molecular structures are represented as molecular fingerprints \citep{zhou2019optimization}, 1D SMILES strings \citep{blaschke2020reinvent, loeffler2024reinvent}, 2D graphs \citep{you2018graph, yang2021hit}, or even transformed into natural language \citep{zholus2025bindgpt, hu20253dmolformer} and are optimized using policy gradients \citep{silver2014deterministic}, Q-learning \citep{watkins1992q}, or PPO \citep{schulman2017proximal} algorithms. While these approaches could be adapted to structure-based drug design using docking scores as rewards, they typically require separate training for each pocket on the fly, and the learned policies cannot be transferred to novel pockets.

\section{Broader impacts}\label{app:impacts}
This work focuses on developing in-silico tools for lead compound design, with potential positive impacts including accelerating the pharmaceutical pipeline and facilitating the development of novel therapeutics. To mitigate risks associated with the misuse of such tools in generating harmful bio-agents, we emphasize that any downstream applications should be accompanied by comprehensive wet-lab validation and thorough ethical review.

\end{document}